\documentclass[10pt,twocolumn,letterpaper]{article}

\usepackage[pagenumbers]{cvpr} %

\usepackage{multirow}
\usepackage{colortbl}
\usepackage{arydshln}
\definecolor{oursrow}{RGB}{222,235,247}
\newcommand{\first}[1]{\textbf{#1}}
\newcommand{\second}[1]{\underline{#1}}

\newcommand{\dgrey}[1]{\textcolor{gray}{#1}}
\newcommand{\method}{SparTrack3D}

\definecolor{cvprblue}{rgb}{0.21,0.49,0.74}
\usepackage[pagebackref,breaklinks,colorlinks,allcolors=cvprblue]{hyperref}

\title{SparTrack3D: Spatial Attention Distributions\\for Robust Tracking in 3D}

\author{
Mingqi Jiang$^{1,2}$ \quad
Aravindhan K Krishnan$^{2}$ \quad
Nilesh Suriyarachchi$^{2}$ \\
Omid Alizadeh$^{2}$ \quad
Li Fuxin$^{\dagger 1}$ \quad
Luca Carlone$^{\dagger 2,3}$ \\[0.5em]
$^{1}$Oregon State University \quad
$^{2}$Amazon \quad
$^{3}$MIT \\[0.3em]
{\small $^{\dagger}$Equal advising}
}

\newcommand{\TabTapvidVis}{%
\begin{table*}[t]
\centering
\caption{\textbf{3D point tracking on TAPVid-3D}, ground-truth-visible points. $\Omega$: VGGT-$\Omega$ geometry; --: native geometry. OA: all point-frames. \textbf{Bold} / \underline{underline}: best / second-best, ranked within each geometry or block of a split table, in all tables.}
\label{tab:tapvid3d}
\vspace{-2.5mm}
\setlength{\tabcolsep}{3pt}
\renewcommand{\arraystretch}{1.1}
\resizebox{\textwidth}{!}{%
\begin{tabular}{l l ccccc ccccc ccccc ccccc}
\toprule
\multirow{2}{*}{Method} & \multirow{2}{*}{Geo} & \multicolumn{5}{c}{Aria (ADT)} & \multicolumn{5}{c}{DriveTrack} & \multicolumn{5}{c}{PStudio} & \multicolumn{5}{c}{\textbf{Average}} \\
\cmidrule(lr){3-7}\cmidrule(lr){8-12}\cmidrule(lr){13-17}\cmidrule(lr){18-22}
 & & AJ-P$\uparrow$ & APD-P$\uparrow$ & AJ-N$\uparrow$ & APD-N$\uparrow$ & OA$\uparrow$ & AJ-P$\uparrow$ & APD-P$\uparrow$ & AJ-N$\uparrow$ & APD-N$\uparrow$ & OA$\uparrow$ & AJ-P$\uparrow$ & APD-P$\uparrow$ & AJ-N$\uparrow$ & APD-N$\uparrow$ & OA$\uparrow$ & AJ-P$\uparrow$ & APD-P$\uparrow$ & AJ-N$\uparrow$ & APD-N$\uparrow$ & OA$\uparrow$ \\
\midrule
CoTracker3 & $\Omega$ & 32.4 & 43.1 & 47.4 & 61.4 & \second{93.1} & 20.6 & 29.1 & 59.1 & 73.2 & \second{89.1} & 20.0 & 29.9 & 48.3 & 64.0 & 87.1 & 24.3 & 34.0 & 51.6 & 66.2 & 89.8 \\
SpatialTracker & $\Omega$ & 20.7 & 29.8 & 35.1 & 47.7 & 90.2 & 9.2 & 15.8 & 43.4 & 59.1 & 84.5 & 17.9 & 28.0 & 45.1 & 62.0 & 83.2 & 16.0 & 24.5 & 41.2 & 56.3 & 86.0 \\
SpatialTracker-v2 & -- & 24.6 & 34.7 & -- & -- & \first{93.6} & 17.6 & 26.1 & -- & -- & \first{90.8} & \first{21.9} & \first{32.1} & -- & -- & \second{87.4} & 21.4 & 31.0 & -- & -- & \first{90.6} \\
DELTA & $\Omega$ & 29.9 & 39.4 & 43.8 & 55.9 & 89.5 & 20.1 & 29.1 & \first{59.9} & 73.9 & 88.8 & 20.0 & 30.2 & 46.7 & 63.8 & 82.9 & 23.3 & 32.9 & 50.1 & 64.6 & 87.1 \\
DELTAv2 & $\Omega$ & 30.9 & 40.7 & 44.3 & 57.3 & 88.8 & \second{21.1} & \second{30.1} & \first{59.9} & \second{74.4} & 87.7 & 19.9 & 30.7 & 46.6 & 64.6 & 82.8 & 23.9 & 33.8 & 50.3 & 65.4 & 86.4 \\
TAPIP3D & $\Omega$ & 37.2 & \second{48.5} & \second{52.3} & \second{66.2} & 91.6 & 20.5 & 29.4 & 57.5 & 73.2 & 85.1 & 19.6 & 30.4 & 47.8 & \second{65.0} & 84.2 & \second{25.8} & \second{36.1} & \second{52.5} & \second{68.1} & 87.0 \\
Point4D & -- & 4.5 & 9.1 & 11.2 & 22.8 & 70.0 & 2.0 & 3.5 & 14.5 & 24.7 & 81.0 & 9.2 & 15.7 & 32.8 & 47.8 & 78.9 & 5.2 & 9.4 & 19.5 & 31.8 & 76.6 \\
Point4D & $\Omega$ & 9.1 & 17.8 & 16.1 & 33.0 & 70.8 & 4.7 & 8.5 & 24.7 & 39.2 & 80.9 & 9.7 & 15.2 & 30.6 & 43.0 & 78.0 & 7.8 & 13.8 & 23.8 & 38.4 & 76.5 \\
TrackEverything & $\Omega$ & \second{38.2} & 48.3 & 51.4 & 63.9 & 90.0 & 18.3 & 27.3 & 55.1 & 70.7 & 86.1 & 19.6 & 29.1 & \second{48.6} & 64.0 & 86.6 & 25.4 & 34.9 & 51.7 & 66.2 & 87.6 \\
\rowcolor{oursrow} \textbf{\method{} (Ours)} & $\Omega$ & \first{41.6} & \first{51.9} & \first{55.4} & \first{69.1} & \first{93.6} & \first{21.8} & \first{30.9} & \second{59.4} & \first{74.7} & 87.4 & \second{21.4} & \second{31.5} & \first{51.1} & \first{66.2} & \first{89.0} & \first{28.2} & \first{38.1} & \first{55.3} & \first{70.0} & \second{90.0} \\
\bottomrule
\end{tabular}}
\end{table*}
}

\newcommand{\TabTapvidOcc}{%
\begin{table*}[t]
\centering
\caption{\textbf{3D point tracking on TAPVid-3D}, ground-truth-occluded points. $\Omega$: VGGT-$\Omega$ geometry; --: native geometry. N/A: a {2D} tracker has no trajectory for occluded points.}
\label{tab:tapvid3d_occ}
\vspace{-2.5mm}
\setlength{\tabcolsep}{3pt}
\renewcommand{\arraystretch}{1.1}
\resizebox{\textwidth}{!}{%
\begin{tabular}{l l cccc cccc cccc cccc}
\toprule
\multirow{2}{*}{Method} & \multirow{2}{*}{Geo} & \multicolumn{4}{c}{Aria (ADT)} & \multicolumn{4}{c}{DriveTrack} & \multicolumn{4}{c}{PStudio} & \multicolumn{4}{c}{\textbf{Average}} \\
\cmidrule(lr){3-6}\cmidrule(lr){7-10}\cmidrule(lr){11-14}\cmidrule(lr){15-18}
 & & AJ$_\text{occ}$-P$\uparrow$ & APD$_\text{occ}$-P$\uparrow$ & AJ$_\text{occ}$-N$\uparrow$ & APD$_\text{occ}$-N$\uparrow$ & AJ$_\text{occ}$-P$\uparrow$ & APD$_\text{occ}$-P$\uparrow$ & AJ$_\text{occ}$-N$\uparrow$ & APD$_\text{occ}$-N$\uparrow$ & AJ$_\text{occ}$-P$\uparrow$ & APD$_\text{occ}$-P$\uparrow$ & AJ$_\text{occ}$-N$\uparrow$ & APD$_\text{occ}$-N$\uparrow$ & AJ$_\text{occ}$-P$\uparrow$ & APD$_\text{occ}$-P$\uparrow$ & AJ$_\text{occ}$-N$\uparrow$ & APD$_\text{occ}$-N$\uparrow$ \\
\midrule
CoTracker3 & $\Omega$ & N/A & N/A & N/A & N/A & N/A & N/A & N/A & N/A & N/A & N/A & N/A & N/A & N/A & N/A & N/A & N/A \\
SpatialTracker & $\Omega$ & 3.3 & 7.1 & 10.0 & 19.1 & 2.0 & 10.1 & 10.1 & 44.9 & 4.6 & 13.9 & 17.1 & 43.7 & 3.3 & 10.4 & 12.4 & 35.9 \\
DELTA & $\Omega$ & 4.3 & 9.2 & 10.4 & 20.4 & 6.0 & 18.6 & \second{19.6} & 58.9 & 5.7 & 15.6 & 19.6 & 45.5 & 5.3 & 14.4 & 16.6 & 41.6 \\
DELTAv2 & $\Omega$ & 4.8 & 10.0 & 11.5 & 22.0 & 6.0 & 18.8 & 19.0 & 59.1 & 6.2 & 16.5 & 20.7 & 47.3 & 5.6 & 15.1 & 17.1 & 42.8 \\
TAPIP3D & $\Omega$ & 13.2 & 21.9 & 32.9 & 47.5 & 4.3 & 17.8 & 13.2 & 57.5 & 4.2 & 15.6 & 16.0 & 48.0 & 7.3 & 18.4 & 20.7 & 51.0 \\
Point4D & -- & 0.5 & 2.0 & 3.9 & 11.1 & 0.2 & 1.4 & 1.5 & 13.2 & 2.4 & 8.6 & 11.2 & 36.4 & 1.0 & 4.0 & 5.5 & 20.2 \\
Point4D & $\Omega$ & 0.7 & 2.6 & 4.4 & 12.3 & 0.2 & 2.2 & 2.1 & 19.7 & 0.9 & 4.2 & 6.8 & 24.2 & 0.6 & 3.0 & 4.5 & 18.7 \\
TrackEverything & $\Omega$ & \second{15.6} & \second{25.5} & \second{37.2} & \second{52.6} & \second{6.7} & \second{20.3} & 19.5 & \second{59.4} & \second{6.5} & \second{17.4} & \second{22.7} & \second{50.3} & \second{9.6} & \second{21.1} & \second{26.4} & \second{54.1} \\
\rowcolor{oursrow} \textbf{\method{} (Ours)} & $\Omega$ & \first{18.2} & \first{28.6} & \first{42.5} & \first{57.9} & \first{6.8} & \first{21.2} & \first{19.8} & \first{61.8} & \first{8.5} & \first{19.9} & \first{27.0} & \first{53.2} & \first{11.2} & \first{23.2} & \first{29.8} & \first{57.6} \\
\bottomrule
\end{tabular}}
\vspace{-2.5mm}
\end{table*}
}

\newcommand{\TabDynRep}{%
\begin{table}[t]
\centering
\caption{\textbf{3D point tracking on Dynamic Replica.} GT: ground-truth geometry; $\Omega$: VGGT-$\Omega$ geometry. OA: all point-frames. \#Data: number of training datasets. $^\dagger$: trained on Dynamic Replica. \method{} (Ours, Kubric): trained on Kubric only. N/A: a {2D} tracker has no trajectory for occluded points.}
\label{tab:dynrep}
\vspace{-2.5mm}
\setlength{\tabcolsep}{3pt}
\renewcommand{\arraystretch}{1.1}
\resizebox{\linewidth}{!}{%
\begin{tabular}{l l c cccc cccc c}
\toprule
\multirow{2}{*}{Method} & \multirow{2}{*}{Geo} & \multirow{2}{*}{\#Data} & \multicolumn{4}{c}{GT-Vis} & \multicolumn{4}{c}{GT-Occ} & \multirow{2}{*}{OA$\uparrow$} \\
\cmidrule(lr){4-7}\cmidrule(lr){8-11}
 & & & AJ-P$\uparrow$ & APD-P$\uparrow$ & AJ-N$\uparrow$ & APD-N$\uparrow$ & AJ$_\text{occ}$-P$\uparrow$ & APD$_\text{occ}$-P$\uparrow$ & AJ$_\text{occ}$-N$\uparrow$ & APD$_\text{occ}$-N$\uparrow$ & \\
\midrule
CoTracker3 & GT & 2 & 29.7 & 40.6 & 47.3 & 64.6 & N/A & N/A & N/A & N/A & 85.4 \\
TAPIP3D & GT & 1 & 55.7 & 72.3 & 70.4 & 87.5 & 23.7 & 44.5 & 38.2 & 68.2 & 86.7 \\
Point4D$^\dagger$ & GT & 12 & 21.6 & 33.9 & 43.8 & 61.8 & 9.7 & 22.8 & 24.5 & 51.0 & 83.8 \\
TrackEverything$^\dagger$ & GT & 3 & 58.5 & 72.9 & \second{76.0} & \second{89.1} & \second{33.7} & 55.0 & \first{52.0} & \second{77.9} & \second{91.6} \\
\rowcolor{oursrow} \textbf{\method{} (Ours, Kubric)} & GT & 1 & \second{62.2} & \second{76.9} & 73.2 & 88.8 & 28.4 & \second{55.6} & 40.8 & 73.0 & 87.7 \\
\rowcolor{oursrow} \textbf{\method{} (Ours)} & GT & 9 & \first{63.5} & \first{80.4} & \first{77.2} & \first{92.0} & \first{37.2} & \first{61.6} & \second{51.3} & \first{78.1} & \first{91.7} \\
\midrule
CoTracker3 & $\Omega$ & 2 & 18.1 & 28.7 & 37.9 & 53.7 & N/A & N/A & N/A & N/A & \second{86.3} \\
TAPIP3D & $\Omega$ & 1 & 19.5 & \second{30.3} & 38.6 & 55.0 & 7.6 & 16.9 & 19.1 & 40.3 & 83.3 \\
Point4D$^\dagger$ & $\Omega$ & 12 & 16.1 & 24.9 & 35.6 & 50.9 & 5.8 & 14.1 & 17.6 & 38.4 & 82.2 \\
TrackEverything$^\dagger$ & $\Omega$ & 3 & 19.6 & 29.9 & \second{40.2} & \second{55.6} & \second{8.3} & \second{18.7} & \first{23.1} & \first{44.3} & 86.0 \\
\rowcolor{oursrow} \textbf{\method{} (Ours, Kubric)} & $\Omega$ & 1 & \second{20.3} & 29.9 & 39.9 & 54.8 & 7.5 & 17.6 & 19.9 & 41.4 & 85.0 \\
\rowcolor{oursrow} \textbf{\method{} (Ours)} & $\Omega$ & 9 & \first{20.9} & \first{30.7} & \first{41.5} & \first{56.4} & \first{8.7} & \first{19.3} & \second{22.9} & \second{44.2} & \first{86.6} \\
\bottomrule
\end{tabular}}
\vspace{-3.5mm}
\end{table}
}

\newcommand{\TabBehavior}{%
\begin{table}[t]
\centering
\caption{\textbf{3D point tracking through occlusion on BEHAVIOR-1K.} GT: ground-truth geometry; $\Omega$: VGGT-$\Omega$ geometry. OA: all point-frames. \#Data: number of training datasets. $^\dagger$: trained on the BEHAVIOR-1K training split, whose videos are disjoint from the evaluation videos. \method{} (Ours, Kubric): trained on Kubric only. N/A: a {2D} tracker has no trajectory for occluded points.}
\label{tab:b1k}
\vspace{-2.5mm}
\setlength{\tabcolsep}{3pt}
\renewcommand{\arraystretch}{1.1}
\resizebox{\linewidth}{!}{%
\begin{tabular}{l l c cccc cccc c}
\toprule
\multirow{2}{*}{Method} & \multirow{2}{*}{Geo} & \multirow{2}{*}{\#Data} & \multicolumn{4}{c}{GT-Vis} & \multicolumn{4}{c}{GT-Occ} & \multirow{2}{*}{OA$\uparrow$} \\
\cmidrule(lr){4-7}\cmidrule(lr){8-11}
 & & & AJ-P$\uparrow$ & APD-P$\uparrow$ & AJ-N$\uparrow$ & APD-N$\uparrow$ & AJ$_\text{occ}$-P$\uparrow$ & APD$_\text{occ}$-P$\uparrow$ & AJ$_\text{occ}$-N$\uparrow$ & APD$_\text{occ}$-N$\uparrow$ & \\
\midrule
CoTracker3 & GT & 2 & 23.9 & 39.1 & 29.5 & 48.1 & N/A & N/A & N/A & N/A & 77.1 \\
SpatialTracker-v2 & GT & 17 & 14.9 & 33.4 & 19.3 & 42.6 & 3.4 & 8.5 & 5.3 & 12.7 & 70.0 \\
TAPIP3D & GT & 1 & 34.6 & 55.4 & 39.0 & 63.2 & 9.4 & 20.0 & 12.7 & 26.0 & 74.0 \\
Point4D & GT & 12 & 3.5 & 8.2 & 5.1 & 12.9 & 1.6 & 4.1 & 2.5 & 6.3 & 62.5 \\
TrackEverything & GT & 3 & 22.1 & 36.1 & 26.7 & 44.9 & 12.2 & 22.7 & 16.2 & 29.1 & 76.0 \\
\rowcolor{oursrow} \textbf{\method{} (Ours, Kubric)} & GT & 1 & \second{34.9} & \second{56.3} & \second{40.2} & \second{63.4} & \second{14.9} & \second{27.4} & \second{19.5} & \second{34.5} & \second{80.3} \\
\rowcolor{oursrow} \textbf{\method{} (Ours)$^\dagger$} & GT & 9 & \first{59.5} & \first{77.8} & \first{65.2} & \first{84.3} & \first{42.7} & \first{59.9} & \first{52.7} & \first{70.5} & \first{89.7} \\
\midrule
CoTracker3 & $\Omega$ & 2 & \second{14.3} & \second{25.4} & \second{19.9} & \second{34.5} & N/A & N/A & N/A & N/A & \second{77.1} \\
SpatialTracker-v2 & $\Omega$ & 17 & 10.4 & 23.1 & 14.5 & 31.8 & 3.0 & 7.5 & 4.7 & 11.3 & 70.0 \\
TAPIP3D & $\Omega$ & 1 & 13.0 & 24.3 & 17.3 & 32.6 & 3.8 & 10.0 & 5.9 & 14.7 & 69.8 \\
Point4D & $\Omega$ & 12 & 2.8 & 6.8 & 4.3 & 11.0 & 1.3 & 3.6 & 2.2 & 5.6 & 61.1 \\
TrackEverything & $\Omega$ & 3 & 11.3 & 20.5 & 15.0 & 27.5 & \second{6.4} & \second{13.4} & \second{8.9} & \second{18.0} & 71.1 \\
\rowcolor{oursrow} \textbf{\method{} (Ours, Kubric)} & $\Omega$ & 1 & 13.8 & 24.5 & 18.3 & 31.8 & 5.9 & 12.5 & 8.3 & 17.2 & 74.0 \\
\rowcolor{oursrow} \textbf{\method{} (Ours)$^\dagger$} & $\Omega$ & 9 & \first{18.6} & \first{30.5} & \first{24.8} & \first{39.7} & \first{13.6} & \first{22.7} & \first{18.9} & \first{30.1} & \first{81.9} \\
\bottomrule
\end{tabular}}
\vspace{-2.5mm}
\end{table}
}

\newcommand{\TabAblation}{%
\begin{table}[t]
\centering
\caption{\textbf{Ablation of the spatial attention distribution}, with models trained on Kubric only. Train / Test: whether the 3D neighborhood attention uses it in training and at test time. GT: ground-truth geometry; $\Omega$: VGGT-$\Omega$ geometry. OA: all point-frames.}
\label{tab:ablation}
\vspace{-2.5mm}
\setlength{\tabcolsep}{3pt}
\renewcommand{\arraystretch}{1.1}
\resizebox{\linewidth}{!}{%
\begin{tabular}{cc l cccc cccc c}
\toprule
\multicolumn{2}{c}{Attention distribution} & \multirow{2}{*}{Geo} & \multicolumn{4}{c}{Visible} & \multicolumn{4}{c}{Occluded} & \multirow{2}{*}{OA$\uparrow$} \\
\cmidrule(lr){1-2}\cmidrule(lr){4-7}\cmidrule(lr){8-11}
Train & Test & & AJ-P$\uparrow$ & APD-P$\uparrow$ & AJ-N$\uparrow$ & APD-N$\uparrow$ & AJ$_\text{occ}$-P$\uparrow$ & APD$_\text{occ}$-P$\uparrow$ & AJ$_\text{occ}$-N$\uparrow$ & APD$_\text{occ}$-N$\uparrow$ & \\
\midrule
\multicolumn{12}{l}{\textit{BEHAVIOR-1K}} \\
$\times$ & $\times$ & GT & 33.9 & 54.7 & 38.7 & 61.8 & 11.0 & 22.1 & 14.3 & 27.8 & 78.0 \\
\checkmark & \checkmark & GT & \first{34.9} & \first{56.3} & \first{40.2} & \first{63.4} & \first{14.9} & \first{27.4} & \first{19.5} & \first{34.5} & \first{80.3} \\
\checkmark & $\times$ & GT & \second{34.1} & \second{55.6} & \second{39.3} & \second{62.7} & \second{14.5} & \second{26.8} & \second{19.0} & \second{33.7} & \second{80.0} \\
\cdashline{1-12}
$\times$ & $\times$ & $\Omega$ & \first{14.1} & \first{24.9} & \first{18.4} & \first{32.4} & 5.4 & \second{11.8} & \second{7.7} & 16.2 & 73.6 \\
\checkmark & \checkmark & $\Omega$ & \second{13.8} & 24.5 & \second{18.3} & 31.8 & \first{5.9} & \first{12.5} & \first{8.3} & \first{17.2} & \second{74.0} \\
\checkmark & $\times$ & $\Omega$ & \second{13.8} & \second{24.7} & \first{18.4} & \second{32.1} & \second{5.8} & \first{12.5} & \first{8.3} & \second{17.1} & \first{74.2} \\
\midrule
\multicolumn{12}{l}{\textit{Dynamic Replica}} \\
$\times$ & $\times$ & GT & 60.2 & 74.3 & \first{73.2} & 88.1 & 25.8 & 51.6 & 39.0 & 71.1 & \first{87.8} \\
\checkmark & \checkmark & GT & \first{62.2} & \second{76.9} & \first{73.2} & \first{88.8} & \first{28.4} & \second{55.6} & \first{40.8} & \first{73.0} & \second{87.7} \\
\checkmark & $\times$ & GT & \second{61.6} & \first{77.0} & \second{72.2} & \second{88.6} & \second{27.6} & \first{55.7} & \second{40.0} & \second{72.7} & 87.4 \\
\cdashline{1-12}
$\times$ & $\times$ & $\Omega$ & \first{20.4} & \first{31.1} & \second{39.4} & \first{55.9} & \second{7.1} & \first{18.3} & 18.7 & \first{41.9} & 84.0 \\
\checkmark & \checkmark & $\Omega$ & \second{20.3} & 29.9 & \first{39.9} & 54.8 & \first{7.5} & 17.6 & \second{19.9} & 41.4 & \first{85.0} \\
\checkmark & $\times$ & $\Omega$ & \first{20.4} & \second{30.0} & \first{39.9} & \second{55.0} & \first{7.5} & \second{17.7} & \first{20.0} & \second{41.6} & \second{84.9} \\
\bottomrule
\end{tabular}}
\end{table}
}

\newcommand{\TabGeometry}{%
\begin{table}[t]
\centering
\caption{\textbf{Geometry source} of \method{} on full TAPVid-3D, averaged over three subsets. OA: all point-frames.}
\label{tab:geometry}
\vspace{-2.5mm}
\setlength{\tabcolsep}{3pt}
\renewcommand{\arraystretch}{1.1}
\resizebox{\linewidth}{!}{%
\begin{tabular}{l cccc cccc c}
\toprule
\multirow{2}{*}{Geometry} & \multicolumn{4}{c}{Visible} & \multicolumn{4}{c}{Occluded} & \multirow{2}{*}{OA$\uparrow$} \\
\cmidrule(lr){2-5}\cmidrule(lr){6-9}
 & AJ-P$\uparrow$ & APD-P$\uparrow$ & AJ-N$\uparrow$ & APD-N$\uparrow$ & AJ$_\text{occ}$-P$\uparrow$ & APD$_\text{occ}$-P$\uparrow$ & AJ$_\text{occ}$-N$\uparrow$ & APD$_\text{occ}$-N$\uparrow$ & \\
\midrule
MegaSaM & 19.8 & 28.7 & 45.9 & 59.9 & 8.0 & 17.1 & 23.7 & 47.8 & 89.6 \\
VGGT-$\Omega$ & \first{28.2} & \first{38.1} & \first{55.3} & \first{70.0} & \first{11.2} & \first{23.2} & \first{29.8} & \first{57.6} & \first{90.0} \\
\bottomrule
\end{tabular}}
\vspace{-3.5mm}
\end{table}
}

\newcommand{\TabShortVis}{%
\begin{table*}[t]
\centering
\caption{\textbf{3D point tracking on the first 48 frames of TAPVid-3D minival}, ground-truth-visible points. $\Omega$: VGGT-$\Omega$ geometry; --: native geometry. OA: all point-frames. \textbf{Bold} / \underline{underline}: best / second-best, ranked within each geometry or block of a split table, in all tables. D4RT (grey): numbers from its paper, not ranked.}
\label{tab:supp:short}
\setlength{\tabcolsep}{3pt}
\renewcommand{\arraystretch}{1.1}
\resizebox{\textwidth}{!}{%
\begin{tabular}{l l ccccc ccccc ccccc ccccc}
\toprule
\multirow{2}{*}{Method} & \multirow{2}{*}{Geo} & \multicolumn{5}{c}{Aria (ADT)} & \multicolumn{5}{c}{DriveTrack} & \multicolumn{5}{c}{PStudio} & \multicolumn{5}{c}{\textbf{Average}} \\
\cmidrule(lr){3-7}\cmidrule(lr){8-12}\cmidrule(lr){13-17}\cmidrule(lr){18-22}
 & & AJ-P$\uparrow$ & APD-P$\uparrow$ & AJ-N$\uparrow$ & APD-N$\uparrow$ & OA$\uparrow$ & AJ-P$\uparrow$ & APD-P$\uparrow$ & AJ-N$\uparrow$ & APD-N$\uparrow$ & OA$\uparrow$ & AJ-P$\uparrow$ & APD-P$\uparrow$ & AJ-N$\uparrow$ & APD-N$\uparrow$ & OA$\uparrow$ & AJ-P$\uparrow$ & APD-P$\uparrow$ & AJ-N$\uparrow$ & APD-N$\uparrow$ & OA$\uparrow$ \\
\midrule
CoTracker3 & $\Omega$ & 32.7 & 42.8 & 47.1 & 60.3 & 94.1 & 19.6 & 27.7 & 52.9 & 66.7 & 87.1 & 21.2 & 31.1 & 49.0 & 63.8 & 89.1 & 24.5 & 33.9 & 49.7 & 63.6 & 90.1 \\
SpatialTracker & $\Omega$ & 26.6 & 35.9 & 41.5 & 54.0 & 92.9 & 9.6 & 16.6 & 40.6 & 55.5 & 84.0 & 20.2 & 30.3 & 47.5 & 63.4 & 86.2 & 18.8 & 27.6 & 43.2 & 57.6 & 87.7 \\
SpatialTracker-v2 & -- & 33.0 & 44.2 & 49.1 & 63.3 & 94.2 & 19.8 & 29.0 & 54.5 & 69.3 & 87.7 & 16.8 & 26.2 & 41.7 & 58.1 & 84.0 & 23.2 & 33.1 & 48.4 & 63.5 & 88.6 \\
SpatialTracker-v2 & $\Omega$ & 33.2 & 42.9 & 47.6 & 60.4 & 94.2 & 18.9 & 27.3 & 53.0 & 67.2 & \second{87.8} & 16.4 & 25.6 & 40.9 & 57.3 & 83.9 & 22.8 & 31.9 & 47.2 & 61.6 & 88.6 \\
DELTA & $\Omega$ & 33.9 & 44.4 & 48.4 & 61.7 & 92.7 & 19.0 & 27.2 & 53.8 & 67.2 & 86.8 & 21.0 & 31.2 & 47.4 & 64.1 & 85.0 & 24.6 & 34.3 & 49.9 & 64.3 & 88.2 \\
DELTAv2 & $\Omega$ & 34.0 & 44.8 & 48.3 & 62.2 & 91.9 & 19.9 & 28.3 & 54.2 & 68.1 & 86.6 & 20.9 & 31.4 & 47.1 & 64.2 & 84.2 & 24.9 & 34.8 & 49.9 & 64.8 & 87.6 \\
TAPIP3D & $\Omega$ & \second{39.3} & \second{48.8} & \second{53.6} & \second{66.1} & 92.4 & 20.5 & 27.7 & 52.8 & 66.6 & 85.2 & 21.6 & 32.1 & 50.3 & \second{66.0} & 87.0 & \second{27.2} & \second{36.2} & \second{52.2} & \second{66.2} & 88.2 \\
Point4D & -- & 11.4 & 18.6 & 22.9 & 34.8 & 78.9 & 3.6 & 5.4 & 16.2 & 27.3 & 78.1 & 15.7 & 22.0 & 40.8 & 53.2 & 82.1 & 10.2 & 15.3 & 26.6 & 38.4 & 79.7 \\
Point4D & $\Omega$ & 17.2 & 29.9 & 28.7 & 46.5 & 78.8 & 4.7 & 8.8 & 22.8 & 37.2 & 78.2 & 12.6 & 15.1 & 35.8 & 41.5 & 81.2 & 11.5 & 17.9 & 29.1 & 41.7 & 79.4 \\
Any4D & -- & 15.6 & 22.5 & 28.3 & 40.5 & 85.6 & 11.8 & 18.1 & 39.6 & 54.8 & 77.6 & 10.4 & 16.9 & 35.4 & 49.6 & 81.4 & 12.6 & 19.1 & 34.4 & 48.3 & 81.5 \\
Any4D & $\Omega$ & 12.1 & 18.2 & 24.0 & 35.2 & 83.2 & 6.4 & 11.0 & 34.3 & 47.9 & 80.4 & 5.2 & 9.3 & 26.2 & 39.3 & 77.1 & 7.9 & 12.9 & 28.2 & 40.8 & 80.2 \\
V-DPM & -- & 21.5 & 29.5 & 33.7 & 47.3 & 82.0 & 16.4 & 23.1 & 48.7 & 63.2 & 81.4 & 21.3 & 30.9 & 50.2 & 65.2 & 86.7 & 19.7 & 27.8 & 44.2 & 58.6 & 83.4 \\
V-DPM & $\Omega$ & 21.1 & 28.2 & 32.2 & 44.7 & 82.1 & 10.8 & 15.5 & 38.7 & 51.0 & 81.4 & 17.5 & 26.5 & 44.4 & 59.8 & 86.7 & 16.4 & 23.4 & 38.4 & 51.8 & 83.4 \\
TrackEverything & $\Omega$ & 38.7 & 48.7 & 53.2 & 65.7 & 93.1 & 18.4 & 26.8 & 51.2 & 66.5 & 84.8 & \second{21.9} & 31.6 & \second{51.5} & 65.8 & 89.2 & 26.3 & 35.7 & 52.0 & 66.0 & 89.0 \\
ReLift (AllTracker) & $\Omega$ & 34.4 & 44.8 & 49.0 & 62.0 & 94.3 & 18.9 & 27.2 & 51.3 & 66.4 & 85.2 & 21.4 & 31.4 & 49.8 & 64.7 & 89.0 & 24.9 & 34.5 & 50.0 & 64.4 & 89.5 \\
ReLift (CoWTracker) & $\Omega$ & 34.7 & 45.0 & 49.3 & 62.3 & \first{94.7} & \second{21.5} & \second{29.9} & \second{55.1} & \second{69.4} & 87.6 & \first{22.7} & \first{32.8} & \second{51.5} & \second{66.0} & \first{90.6} & 26.3 & 35.9 & 52.0 & 65.9 & \first{91.0} \\
\rowcolor{oursrow} \textbf{\method{} (Ours)} & $\Omega$ & \first{40.6} & \first{51.1} & \first{55.1} & \first{68.1} & \second{94.5} & \first{22.0} & \first{30.8} & \first{56.5} & \first{70.7} & \first{88.0} & \first{22.7} & \second{32.5} & \first{52.5} & \first{66.5} & \second{90.3} & \first{28.4} & \first{38.1} & \first{54.7} & \first{68.4} & \second{90.9} \\
\dgrey{D4RT} & -- & \dgrey{30.7} & \dgrey{40.8} & -- & -- & \dgrey{92.6} & \dgrey{30.4} & \dgrey{41.0} & -- & -- & \dgrey{87.5} & \dgrey{37.2} & \dgrey{49.6} & -- & -- & \dgrey{89.7} & \dgrey{32.8} & \dgrey{43.8} & -- & -- & \dgrey{89.9} \\
\bottomrule
\end{tabular}}
\end{table*}
}

\newcommand{\TabShortOcc}{%
\begin{table*}[t]
\centering
\caption{\textbf{3D point tracking on the first 48 frames of TAPVid-3D minival}, ground-truth-occluded points. $\Omega$: VGGT-$\Omega$ geometry; --: native geometry. 
N/A: a {2D} tracker has no trajectory for occluded points.}
\label{tab:supp:short_occ}
\setlength{\tabcolsep}{3pt}
\renewcommand{\arraystretch}{1.1}
\resizebox{\textwidth}{!}{%
\begin{tabular}{l l cccc cccc cccc cccc}
\toprule
\multirow{2}{*}{Method} & \multirow{2}{*}{Geo} & \multicolumn{4}{c}{Aria (ADT)} & \multicolumn{4}{c}{DriveTrack} & \multicolumn{4}{c}{PStudio} & \multicolumn{4}{c}{\textbf{Average}} \\
\cmidrule(lr){3-6}\cmidrule(lr){7-10}\cmidrule(lr){11-14}\cmidrule(lr){15-18}
 & & AJ$_\text{occ}$-P$\uparrow$ & APD$_\text{occ}$-P$\uparrow$ & AJ$_\text{occ}$-N$\uparrow$ & APD$_\text{occ}$-N$\uparrow$ & AJ$_\text{occ}$-P$\uparrow$ & APD$_\text{occ}$-P$\uparrow$ & AJ$_\text{occ}$-N$\uparrow$ & APD$_\text{occ}$-N$\uparrow$ & AJ$_\text{occ}$-P$\uparrow$ & APD$_\text{occ}$-P$\uparrow$ & AJ$_\text{occ}$-N$\uparrow$ & APD$_\text{occ}$-N$\uparrow$ & AJ$_\text{occ}$-P$\uparrow$ & APD$_\text{occ}$-P$\uparrow$ & AJ$_\text{occ}$-N$\uparrow$ & APD$_\text{occ}$-N$\uparrow$ \\
\midrule
CoTracker3 & $\Omega$ & N/A & N/A & N/A & N/A & N/A & N/A & N/A & N/A & N/A & N/A & N/A & N/A & N/A & N/A & N/A & N/A \\
SpatialTracker & $\Omega$ & 8.1 & 16.0 & 17.7 & 32.5 & 3.1 & 11.7 & 12.7 & 44.9 & 6.2 & 17.6 & 20.4 & 48.6 & 5.8 & 15.1 & 16.9 & 42.0 \\
SpatialTracker-v2 & -- & 10.2 & 19.4 & 21.1 & 37.5 & 5.0 & 13.7 & 17.2 & 48.4 & 3.4 & 11.5 & 13.9 & 38.1 & 6.2 & 14.9 & 17.4 & 41.4 \\
SpatialTracker-v2 & $\Omega$ & 11.4 & 19.3 & 21.4 & 36.0 & 5.2 & 14.0 & 17.6 & 48.4 & 3.7 & 11.9 & 14.1 & 38.9 & 6.8 & 15.1 & 17.7 & 41.1 \\
DELTA & $\Omega$ & 10.3 & 20.0 & 19.8 & 36.3 & 6.8 & 16.6 & 20.2 & 52.7 & 7.1 & 19.0 & 22.2 & 50.2 & 8.1 & 18.5 & 20.7 & 46.4 \\
DELTAv2 & $\Omega$ & 10.7 & 21.4 & 20.3 & 38.2 & 6.8 & 16.8 & \second{20.5} & 53.8 & 7.4 & 20.0 & 22.2 & 51.5 & 8.3 & 19.4 & 21.0 & 47.8 \\
TAPIP3D & $\Omega$ & 20.6 & 32.7 & 33.8 & 52.7 & 6.0 & 15.6 & 18.3 & 51.1 & 6.6 & 20.2 & 21.6 & 54.2 & 11.1 & 22.8 & 24.6 & 52.6 \\
Point4D & -- & 1.6 & 8.3 & 5.8 & 23.4 & 0.2 & 1.2 & 2.2 & 12.8 & 3.7 & 13.2 & 12.8 & 40.5 & 1.9 & 7.6 & 6.9 & 25.5 \\
Point4D & $\Omega$ & 2.1 & 11.1 & 6.7 & 27.4 & 0.2 & 2.0 & 2.2 & 16.9 & 1.2 & 5.8 & 8.1 & 27.2 & 1.2 & 6.3 & 5.7 & 23.8 \\
Any4D & -- & 4.5 & 10.5 & 12.4 & 27.8 & 3.9 & 12.5 & 13.7 & 43.9 & 1.9 & 9.1 & 9.0 & 37.2 & 3.4 & 10.7 & 11.7 & 36.3 \\
Any4D & $\Omega$ & 2.6 & 7.6 & 8.6 & 23.0 & 1.4 & 6.9 & 7.8 & 36.2 & 0.9 & 5.0 & 6.1 & 28.9 & 1.6 & 6.5 & 7.5 & 29.4 \\
V-DPM & -- & 7.2 & 16.7 & 15.8 & 35.5 & 6.3 & 16.8 & 17.8 & 51.6 & 5.6 & 19.6 & 18.4 & 51.9 & 6.4 & 17.7 & 17.3 & 46.3 \\
V-DPM & $\Omega$ & 3.4 & 9.8 & 8.4 & 22.6 & 0.8 & 5.1 & 4.4 & 26.8 & 1.5 & 10.2 & 11.2 & 37.9 & 1.9 & 8.4 & 8.0 & 29.1 \\
TrackEverything & $\Omega$ & \second{21.3} & \second{33.6} & \second{34.8} & \second{53.5} & \second{7.8} & \second{17.9} & 20.3 & \second{54.2} & \second{7.7} & \second{21.4} & 24.8 & \second{55.8} & \second{12.3} & \second{24.3} & \second{26.6} & \second{54.5} \\
ReLift (AllTracker) & $\Omega$ & 17.2 & 26.4 & 30.1 & 45.4 & 7.0 & 16.7 & 17.0 & 50.6 & 7.0 & 17.8 & 23.0 & 49.6 & 10.4 & 20.3 & 23.4 & 48.5 \\
ReLift (CoWTracker) & $\Omega$ & 16.3 & 25.9 & 29.4 & 45.0 & 7.0 & 17.0 & 19.7 & 52.4 & 7.5 & 18.5 & \second{25.3} & 50.2 & 10.3 & 20.5 & 24.8 & 49.2 \\
\rowcolor{oursrow} \textbf{\method{} (Ours)} & $\Omega$ & \first{23.5} & \first{35.7} & \first{38.1} & \first{55.4} & \first{8.1} & \first{18.6} & \first{22.7} & \first{56.7} & \first{9.5} & \first{22.8} & \first{27.9} & \first{56.8} & \first{13.7} & \first{25.7} & \first{29.6} & \first{56.3} \\
\bottomrule
\end{tabular}}
\end{table*}
}

\newcommand{\TabTrainingMix}{%
\begin{table}[!ht]
  \centering
  \caption{\textbf{Training mixture.} Sampling ratio of each dataset.}
  \label{tab:supp:mix}
  \small
  \setlength{\tabcolsep}{6pt}
  \begin{tabular}{@{}llr@{}}
    \toprule
    Dataset & Type & Share \\
    \midrule
    Syn4D~\cite{jiang2026syn4d}                     & synthetic & 18.9\% \\
    Kubric~\cite{greff2022kubric,zhang2025tapip3d}  & synthetic & 17.8\% \\
    Kubric-CoTracker3~\cite{cotracker3}             & synthetic & 17.8\% \\
    Kubric-4D~\cite{vanhoorick2024gcd}              & synthetic & 12.5\% \\
    ParallelDomain-4D~\cite{vanhoorick2024gcd}      & synthetic & 9.6\% \\
    BEHAVIOR-1K~\cite{li2024behavior1k}             & synthetic & 3.9\% \\
    Spring~\cite{mehl2023spring}                    & synthetic & 1.9\% \\
    \midrule
    HOI4D~\cite{liu2022hoi4d}                       & real      & 10.5\% \\
    HOT3D~\cite{banerjee2025hot3d}                  & real      & 7.1\% \\
    \bottomrule
  \end{tabular}
\end{table}
}

\newcommand{\TabAblDensity}{%
\begin{table}[!ht]
\centering
\caption{\textbf{Ablation of how the spatial attention distribution enters the attention}, with models trained on Kubric only. GT: ground-truth geometry; $\Omega$: VGGT-$\Omega$ geometry. OA: all point-frames. used: setting of the main paper.}
\label{tab:abl_density}
\setlength{\tabcolsep}{3pt}
\renewcommand{\arraystretch}{1.1}
\resizebox{\linewidth}{!}{%
\begin{tabular}{l l cccc cccc c}
\toprule
\multirow{2}{*}{Added term} & \multirow{2}{*}{Geo} & \multicolumn{4}{c}{Visible} & \multicolumn{4}{c}{Occluded} & \multirow{2}{*}{OA$\uparrow$} \\
\cmidrule(lr){3-6}\cmidrule(lr){7-10}
 & & AJ-P$\uparrow$ & APD-P$\uparrow$ & AJ-N$\uparrow$ & APD-N$\uparrow$ & AJ$_\text{occ}$-P$\uparrow$ & APD$_\text{occ}$-P$\uparrow$ & AJ$_\text{occ}$-N$\uparrow$ & APD$_\text{occ}$-N$\uparrow$ & \\
\midrule
\multicolumn{11}{l}{\textit{BEHAVIOR-1K}} \\
$\log \mathcal{D}_t$ (used) & GT & 34.9 & 56.3 & 40.2 & 63.4 & \first{14.9} & \first{27.4} & \first{19.5} & \first{34.5} & \first{80.3} \\
$\mathcal{D}_t$ & GT & \first{35.8} & \first{56.9} & \first{40.8} & \first{63.8} & 12.3 & 24.2 & 16.5 & 31.2 & \first{80.3} \\
\cdashline{1-11}
$\log \mathcal{D}_t$ (used) & $\Omega$ & 13.8 & 24.5 & \first{18.3} & 31.8 & \first{5.9} & \first{12.5} & \first{8.3} & \first{17.2} & 74.0 \\
$\mathcal{D}_t$ & $\Omega$ & \first{13.9} & \first{24.6} & \first{18.3} & \first{31.9} & 5.3 & 11.4 & 7.6 & 15.9 & \first{74.7} \\
\midrule
\multicolumn{11}{l}{\textit{Dynamic Replica}} \\
$\log \mathcal{D}_t$ (used) & GT & \first{62.2} & \first{76.9} & 73.2 & \first{88.8} & \first{28.4} & \first{55.6} & \first{40.8} & \first{73.0} & 87.7 \\
$\mathcal{D}_t$ & GT & 61.5 & 76.8 & \first{73.3} & 88.7 & 27.7 & 55.0 & 40.5 & 72.5 & \first{88.0} \\
\cdashline{1-11}
$\log \mathcal{D}_t$ (used) & $\Omega$ & \first{20.3} & 29.9 & \first{39.9} & 54.8 & \first{7.5} & 17.6 & \first{19.9} & 41.4 & \first{85.0} \\
$\mathcal{D}_t$ & $\Omega$ & \first{20.3} & \first{30.0} & \first{39.9} & \first{55.0} & \first{7.5} & \first{18.0} & 19.7 & \first{41.8} & 84.8 \\
\bottomrule
\end{tabular}}
\end{table}
}

\newcommand{\TabAblRope}{%
\begin{table}[!ht]
\centering
\caption{\textbf{Spatial attention distribution or a {3D} positional encoding}, with models trained on Kubric only. Point RoPE: no distribution, a rotary encoding of the {3D} offsets in the attention from the query bag to the target bag instead. none: neither. GT: ground-truth geometry; $\Omega$: VGGT-$\Omega$ geometry. OA: all point-frames. used: setting of the main paper.}
\label{tab:abl_rope}
\setlength{\tabcolsep}{3pt}
\renewcommand{\arraystretch}{1.1}
\resizebox{\linewidth}{!}{%
\begin{tabular}{l l cccc cccc c}
\toprule
\multirow{2}{*}{Attention} & \multirow{2}{*}{Geo} & \multicolumn{4}{c}{Visible} & \multicolumn{4}{c}{Occluded} & \multirow{2}{*}{OA$\uparrow$} \\
\cmidrule(lr){3-6}\cmidrule(lr){7-10}
 & & AJ-P$\uparrow$ & APD-P$\uparrow$ & AJ-N$\uparrow$ & APD-N$\uparrow$ & AJ$_\text{occ}$-P$\uparrow$ & APD$_\text{occ}$-P$\uparrow$ & AJ$_\text{occ}$-N$\uparrow$ & APD$_\text{occ}$-N$\uparrow$ & \\
\midrule
\multicolumn{11}{l}{\textit{BEHAVIOR-1K}} \\
none & GT & \second{33.9} & \second{54.7} & \second{38.7} & \second{61.8} & 11.0 & 22.1 & 14.3 & 27.8 & 78.0 \\
Point RoPE~\cite{yuelitept2026} & GT & 33.5 & 54.4 & 37.7 & 61.2 & \second{13.6} & \second{26.4} & \second{17.5} & \second{32.8} & \second{78.2} \\
$\log \mathcal{D}_t$ (used) & GT & \first{34.9} & \first{56.3} & \first{40.2} & \first{63.4} & \first{14.9} & \first{27.4} & \first{19.5} & \first{34.5} & \first{80.3} \\
\cdashline{1-11}
none & $\Omega$ & \first{14.1} & \first{24.9} & \first{18.4} & \first{32.4} & 5.4 & 11.8 & 7.7 & 16.2 & \second{73.6} \\
Point RoPE~\cite{yuelitept2026} & $\Omega$ & 12.8 & 23.4 & 17.0 & 30.7 & \first{6.2} & \second{12.4} & \first{8.7} & \second{16.9} & 73.1 \\
$\log \mathcal{D}_t$ (used) & $\Omega$ & \second{13.8} & \second{24.5} & \second{18.3} & \second{31.8} & \second{5.9} & \first{12.5} & \second{8.3} & \first{17.2} & \first{74.0} \\
\midrule
\multicolumn{11}{l}{\textit{Dynamic Replica}} \\
none & GT & 60.2 & 74.3 & \second{73.2} & 88.1 & 25.8 & 51.6 & 39.0 & 71.1 & \first{87.8} \\
Point RoPE~\cite{yuelitept2026} & GT & \second{62.1} & \first{77.6} & \first{73.5} & \second{88.7} & \second{27.9} & \first{56.8} & \second{39.7} & \first{73.2} & 87.1 \\
$\log \mathcal{D}_t$ (used) & GT & \first{62.2} & \second{76.9} & \second{73.2} & \first{88.8} & \first{28.4} & \second{55.6} & \first{40.8} & \second{73.0} & \second{87.7} \\
\cdashline{1-11}
none & $\Omega$ & \first{20.4} & \first{31.1} & \second{39.4} & \first{55.9} & 7.1 & \first{18.3} & 18.7 & \first{41.9} & 84.0 \\
Point RoPE~\cite{yuelitept2026} & $\Omega$ & 19.9 & \second{30.5} & 39.3 & \second{55.2} & \second{7.3} & \second{17.9} & \second{19.6} & \second{41.8} & \second{84.5} \\
$\log \mathcal{D}_t$ (used) & $\Omega$ & \second{20.3} & 29.9 & \first{39.9} & 54.8 & \first{7.5} & 17.6 & \first{19.9} & 41.4 & \first{85.0} \\
\bottomrule
\end{tabular}}
\end{table}
}

\newcommand{\TabAblK}{%
\begin{table}[!ht]
\centering
\caption{\textbf{Ablation of the neighborhood size} $J$ (the number of neighbors in each bag), with the model trained on Kubric only with $J=32$ and evaluated with each $J$. GT: ground-truth geometry; $\Omega$: VGGT-$\Omega$ geometry. OA: all point-frames. used: setting of the main paper.}
\label{tab:abl_k}
\setlength{\tabcolsep}{3pt}
\renewcommand{\arraystretch}{1.1}
\resizebox{\linewidth}{!}{%
\begin{tabular}{l l cccc cccc c}
\toprule
\multirow{2}{*}{$J$} & \multirow{2}{*}{Geo} & \multicolumn{4}{c}{Visible} & \multicolumn{4}{c}{Occluded} & \multirow{2}{*}{OA$\uparrow$} \\
\cmidrule(lr){3-6}\cmidrule(lr){7-10}
 & & AJ-P$\uparrow$ & APD-P$\uparrow$ & AJ-N$\uparrow$ & APD-N$\uparrow$ & AJ$_\text{occ}$-P$\uparrow$ & APD$_\text{occ}$-P$\uparrow$ & AJ$_\text{occ}$-N$\uparrow$ & APD$_\text{occ}$-N$\uparrow$ & \\
\midrule
\multicolumn{11}{l}{\textit{BEHAVIOR-1K}} \\
$16$ & GT & 34.7 & 55.8 & \second{39.8} & 62.6 & 14.2 & 26.3 & 18.6 & 33.4 & \second{80.1} \\
$32$ (used) & GT & \first{34.9} & \first{56.3} & \first{40.2} & \first{63.4} & \second{14.9} & \second{27.4} & \second{19.5} & \second{34.5} & \first{80.3} \\
$48$ & GT & \first{34.9} & \second{56.2} & 39.7 & \first{63.4} & \first{15.2} & \first{28.0} & \first{20.0} & \first{35.6} & 79.7 \\
\cdashline{1-11}
$16$ & $\Omega$ & \first{13.9} & \first{24.6} & \first{18.4} & \first{31.9} & 5.5 & 11.9 & 7.8 & 16.5 & \first{74.1} \\
$32$ (used) & $\Omega$ & \second{13.8} & \second{24.5} & \second{18.3} & \second{31.8} & \first{5.9} & \second{12.5} & \second{8.3} & \second{17.2} & \second{74.0} \\
$48$ & $\Omega$ & 13.7 & 24.4 & 18.1 & 31.7 & \first{5.9} & \first{12.8} & \first{8.4} & \first{17.4} & 73.8 \\
\midrule
\multicolumn{11}{l}{\textit{Dynamic Replica}} \\
$16$ & GT & 59.1 & 73.9 & \second{72.7} & 87.7 & 26.9 & 51.8 & \second{40.3} & 71.4 & \first{88.1} \\
$32$ (used) & GT & \first{62.2} & \first{76.9} & \first{73.2} & \first{88.8} & \first{28.4} & \second{55.6} & \first{40.8} & \first{73.0} & \second{87.7} \\
$48$ & GT & \second{61.4} & \second{76.6} & \second{72.7} & \second{88.3} & \second{28.0} & \first{56.4} & 40.0 & \second{72.9} & 87.2 \\
\cdashline{1-11}
$16$ & $\Omega$ & \first{20.8} & \first{30.2} & \first{40.4} & \first{55.0} & \first{7.5} & \first{17.7} & \second{19.8} & \first{41.5} & \second{84.9} \\
$32$ (used) & $\Omega$ & \second{20.3} & \second{29.9} & \second{39.9} & \second{54.8} & \first{7.5} & \second{17.6} & \first{19.9} & \second{41.4} & \first{85.0} \\
$48$ & $\Omega$ & 19.8 & 29.4 & 39.3 & 54.3 & 7.3 & 17.4 & 19.6 & 41.2 & \second{84.9} \\
\bottomrule
\end{tabular}}
\end{table}
}

\newcommand{\TabAblLevels}{%
\begin{table}[!ht]
\centering
\caption{\textbf{Ablation of multi-level {3D} neighborhood attention}, with models trained on Kubric only. GT: ground-truth geometry; $\Omega$: VGGT-$\Omega$ geometry. OA: all point-frames. used: setting of the main paper.}
\label{tab:abl_levels}
\setlength{\tabcolsep}{3pt}
\renewcommand{\arraystretch}{1.1}
\resizebox{\linewidth}{!}{%
\begin{tabular}{l l cccc cccc c}
\toprule
\multirow{2}{*}{Levels} & \multirow{2}{*}{Geo} & \multicolumn{4}{c}{Visible} & \multicolumn{4}{c}{Occluded} & \multirow{2}{*}{OA$\uparrow$} \\
\cmidrule(lr){3-6}\cmidrule(lr){7-10}
 & & AJ-P$\uparrow$ & APD-P$\uparrow$ & AJ-N$\uparrow$ & APD-N$\uparrow$ & AJ$_\text{occ}$-P$\uparrow$ & APD$_\text{occ}$-P$\uparrow$ & AJ$_\text{occ}$-N$\uparrow$ & APD$_\text{occ}$-N$\uparrow$ & \\
\midrule
\multicolumn{11}{l}{\textit{BEHAVIOR-1K}} \\
single level (used) & GT & 34.9 & 56.3 & 40.2 & 63.4 & 14.9 & 27.4 & 19.5 & 34.5 & \first{80.3} \\
four levels & GT & \first{37.7} & \first{61.9} & \first{42.5} & \first{68.8} & \first{16.0} & \first{29.8} & \first{21.0} & \first{37.6} & \first{80.3} \\
\cdashline{1-11}
single level (used) & $\Omega$ & 13.8 & 24.5 & 18.3 & 31.8 & 5.9 & 12.5 & 8.3 & 17.2 & 74.0 \\
four levels & $\Omega$ & \first{14.2} & \first{25.7} & \first{19.0} & \first{34.1} & \first{6.6} & \first{13.4} & \first{9.5} & \first{18.7} & \first{76.1} \\
\midrule
\multicolumn{11}{l}{\textit{Dynamic Replica}} \\
single level (used) & GT & \first{62.2} & \first{76.9} & \first{73.2} & \first{88.8} & 28.4 & 55.6 & 40.8 & 73.0 & \first{87.7} \\
four levels & GT & 61.2 & 74.4 & 72.3 & 87.4 & \first{29.8} & \first{57.1} & \first{41.2} & \first{74.4} & 86.8 \\
\cdashline{1-11}
single level (used) & $\Omega$ & \first{20.3} & 29.9 & \first{39.9} & 54.8 & 7.5 & 17.6 & 19.9 & 41.4 & \first{85.0} \\
four levels & $\Omega$ & 19.8 & \first{30.2} & 39.2 & \first{55.1} & \first{7.8} & \first{18.9} & \first{20.2} & \first{42.9} & 84.5 \\
\bottomrule
\end{tabular}}
\end{table}
}

\newcommand{\TabAblBackbone}{%
\begin{table}[!ht]
\centering
\caption{\textbf{Ablation of the geometry foundation backbone} that provides the tracking features, with models trained on Kubric only; the geometry is the same for both. GT: ground-truth geometry; $\Omega$: VGGT-$\Omega$ geometry. OA: all point-frames. used: setting of the main paper.}
\label{tab:abl_backbone}
\setlength{\tabcolsep}{3pt}
\renewcommand{\arraystretch}{1.1}
\resizebox{\linewidth}{!}{%
\begin{tabular}{l l cccc cccc c}
\toprule
\multirow{2}{*}{Backbone} & \multirow{2}{*}{Geo} & \multicolumn{4}{c}{Visible} & \multicolumn{4}{c}{Occluded} & \multirow{2}{*}{OA$\uparrow$} \\
\cmidrule(lr){3-6}\cmidrule(lr){7-10}
 & & AJ-P$\uparrow$ & APD-P$\uparrow$ & AJ-N$\uparrow$ & APD-N$\uparrow$ & AJ$_\text{occ}$-P$\uparrow$ & APD$_\text{occ}$-P$\uparrow$ & AJ$_\text{occ}$-N$\uparrow$ & APD$_\text{occ}$-N$\uparrow$ & \\
\midrule
\multicolumn{11}{l}{\textit{BEHAVIOR-1K}} \\
VGGT-$\Omega$~\cite{wang2026vggtomega} (used) & GT & \first{34.9} & 56.3 & \first{40.2} & 63.4 & \first{14.9} & \first{27.4} & \first{19.5} & \first{34.5} & \first{80.3} \\
DA3~\cite{lin2025da3} & GT & 33.5 & \first{57.5} & 38.1 & \first{63.8} & 12.1 & 24.9 & 15.8 & 31.2 & 77.5 \\
\cdashline{1-11}
VGGT-$\Omega$~\cite{wang2026vggtomega} (used) & $\Omega$ & \first{13.8} & \first{24.5} & \first{18.3} & \first{31.8} & \first{5.9} & \first{12.5} & \first{8.3} & \first{17.2} & \first{74.0} \\
DA3~\cite{lin2025da3} & $\Omega$ & 11.5 & 22.6 & 15.9 & 29.6 & 5.1 & 10.6 & 7.2 & 14.7 & 72.9 \\
\midrule
\multicolumn{11}{l}{\textit{Dynamic Replica}} \\
VGGT-$\Omega$~\cite{wang2026vggtomega} (used) & GT & \first{62.2} & \first{76.9} & \first{73.2} & \first{88.8} & \first{28.4} & \first{55.6} & \first{40.8} & \first{73.0} & \first{87.7} \\
DA3~\cite{lin2025da3} & GT & 57.6 & 75.0 & 69.5 & 87.3 & 25.9 & 55.0 & 37.3 & 72.0 & 85.6 \\
\cdashline{1-11}
VGGT-$\Omega$~\cite{wang2026vggtomega} (used) & $\Omega$ & \first{20.3} & 29.9 & \first{39.9} & 54.8 & \first{7.5} & 17.6 & \first{19.9} & 41.4 & \first{85.0} \\
DA3~\cite{lin2025da3} & $\Omega$ & 19.4 & \first{31.3} & 37.5 & \first{56.0} & 7.2 & \first{18.7} & 18.4 & \first{42.6} & 81.6 \\
\bottomrule
\end{tabular}}
\end{table}
}

\newcommand{\TabSpeed}{%
\begin{table}[!ht]
\centering
\caption{\textbf{Inference speed} on $72$-frame video sequences with $1{,}024$ query points, on one NVIDIA L40S GPU.}
\label{tab:supp:speed}
\setlength{\tabcolsep}{8pt}
\renewcommand{\arraystretch}{1.1}
\begin{tabular}{l r}
\toprule
Method & FPS$\uparrow$ \\
\midrule
TAPIP3D~\cite{zhang2025tapip3d} & \first{9.0} \\
Point4D~\cite{point4d} & 3.5 \\
TrackEverything~\cite{trackeverything} & 6.8 \\
\rowcolor{oursrow} \textbf{\method{} (Ours)} & \second{8.8} \\
\bottomrule
\end{tabular}
\end{table}
}

\newcommand{\TabOccStats}{%
\begin{table}[!ht]
\centering
\caption{\textbf{Share of point-frames whose object or surface is fully (100\%) or at least half ($\geq$50\%) not visible}, in \%, split into static and dynamic ones.}
\label{tab:supp:occstats}
\setlength{\tabcolsep}{4pt}
\renewcommand{\arraystretch}{1.1}
\resizebox{\linewidth}{!}{%
\begin{tabular}{l cc cc}
\toprule
 & \multicolumn{2}{c}{Static} & \multicolumn{2}{c}{Dynamic} \\
\cmidrule(lr){2-3}\cmidrule(lr){4-5}
Dataset & 100\% & $\geq$50\% & 100\% & $\geq$50\% \\
\midrule
TAPVid-3D ADT & 5.7 & 27.5 & 5.7 & 10.4 \\
TAPVid-3D DriveTrack & 2.0 & 9.1 & 1.7 & 5.2 \\
TAPVid-3D PStudio & 0.0 & 0.0 & 0.5 & 7.9 \\
Dynamic Replica & 0.0 & 0.5 & 2.7 & 10.4 \\
BEHAVIOR-1K & 2.0 & 3.9 & 32.4 & 59.6 \\
\bottomrule
\end{tabular}}
\end{table}
}

\begin{document}
\twocolumn[{%
\renewcommand\twocolumn[1][]{#1}%
\maketitle
\begin{center}
  \captionsetup{type=figure}
  \includegraphics[width=0.8\textwidth]{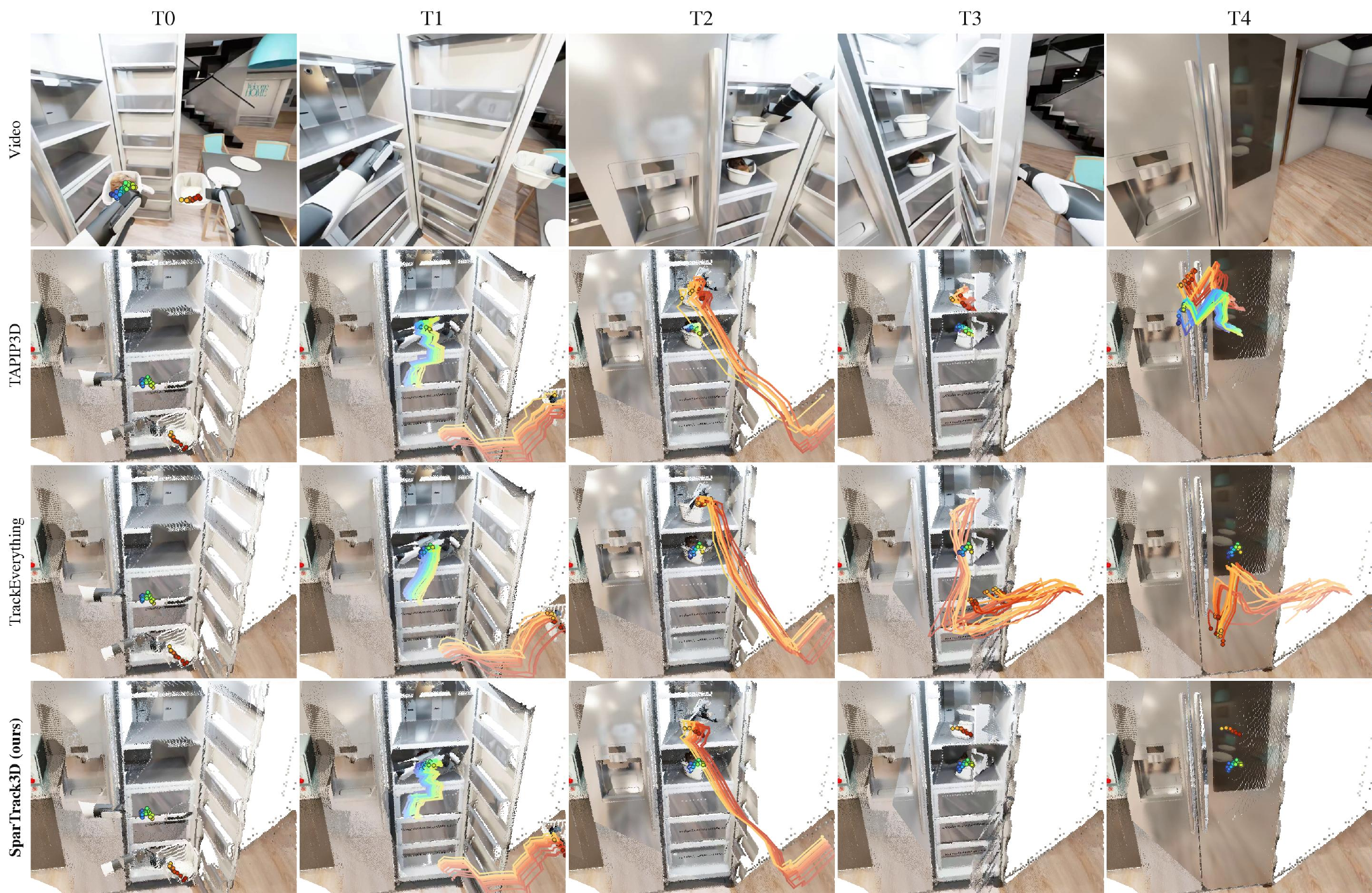}
  \vspace{-2.5mm}
  \captionof{figure}{\textbf{Tracking points with object permanence.} A robot puts two bowls
  on the shelves of a fridge (T0--T2); the door then closes (T4) and hides them. Top: input frames; the colored dots at T0 mark the tracked points. Below: the {3D} tracks of these points on the bowls, drawn over the scene point cloud. Once
  the bowls are hidden, the TAPIP3D tracks move up onto the door and the TrackEverything
  tracks of the upper bowl leave the fridge, while the \method{} tracks stay on the shelves
  where the bowls were placed.}
  \label{fig:teaser}
\end{center}
\vspace{0.5em}
}]
\begin{abstract}
Tracking points in {3D} through occlusion remains challenging. {2D} point trackers follow
points through occlusions, but cannot recover the {3D} position of a hidden
point. {3D} trackers and feedforward {4D} reconstruction models locate points from
image features, so once a point is hidden their predictions drift onto the occluder.
Standard evaluation rarely exposes this failure: the standard metrics score {3D} positions
only on visible frames, and most occluded points in the standard benchmarks are static
background or are hidden only briefly. We address both the tracker and its evaluation.
We propose \method{}, a new 3D point tracker that jointly predicts each point’s position and a spatial attention distribution over the surrounding 3D space to guide neighborhood attention.
To
evaluate tracking through occlusion, we extend the standard {3D} tracking metrics to
occluded frames and build a benchmark in the BEHAVIOR-1K simulator, in which a robot puts
objects into containers and closes them, hiding the objects for long periods. On the full
TAPVid-3D benchmark, Dynamic Replica, and BEHAVIOR-1K, \method{} sets a new state of the art on both
visible and occluded points, with the largest gains on occluded points.
Project page: \href{https://mingqij.github.io/spartrack3d/}{mingqij.github.io/spartrack3d}
\end{abstract}    

\section{Introduction}
\label{sec:intro}

Objects in a video often become temporarily occluded, yet their motion continues: 
a person walks behind a pillar, or a closing drawer carries its contents out of sight. 
As humans, we understand that these objects continue to exist ---and may continue to move--- even when we can no longer see them. 
This is known as \emph{object permanence}.

Reasoning about object permanence is a fundamental ability for point tracking in computer vision.
Modern {2D} point
trackers~\cite{harley2022pips,doersch2023tapir,karaev2024cotracker,cotracker3,cho2024locotrack,harley2025alltracker} predict visibility in every frame and already
carry points through occlusions in the image, but a {2D} track does not give the {3D}
position of a hidden point, since the depth map at that pixel belongs to the occluder.
{3D} point tracking~\cite{tapvid3d} therefore asks for the {3D} position of the point in
every frame, including the frames where it cannot be seen. {3D}
trackers~\cite{spatialtracker,spatrackv2,delta,deltav2,zhang2025tapip3d,trackeverything} and
feed-forward {4D} reconstruction
models~\cite{d4rt,point4d,karhade2025any4d,sucar2026vdpm} estimate this trajectory in {3D} directly. They
locate the point in each frame from image features, through correlations, {3D}
neighborhoods, or learned queries, and leave occlusion to attention over time.

Once the point is occluded, however, its appearance features are no longer there, and its
predicted track could drift onto its occluder with many methods (\cref{fig:teaser}). The standard TAPVid-3D
metrics score {3D} position only on visible frames~\cite{tapvid3d}, so this failure is
rarely measured on its own. In this paper, we ask: can a {3D} point tracker keep a point it
cannot see, and how do we measure whether it does?

We address both questions. 
We present a new 3D point tracker, dubbed \emph{\method{}}. Inspired by classical Kalman filters for tracking, we believe that a tracked 3D point should have a spatial prior that indicates which points are more relevant to its track. Especially when it is occluded, it should understand not to drift to faraway points merely based on attention. Based on this idea, we propose to predict an additional \emph{spatial attention distribution}
for every point and frame: a distribution over {3D} space around the estimate. 
The distribution is then used to modify the {3D} neighborhood attention in the next refinement iteration to improve the point track, which allows the model to utilize a 3D spatial prior for more robust tracking with less drift.

To measure whether a tracker keeps hidden points, we extend the standard metrics to
occluded points: we compute them on the occluded point-frames with the same thresholds as
on visible ones, so the two are directly comparable.
Existing benchmarks do contain occluded trajectories, but most of them are static
background or are hidden only briefly; moving objects that stay completely hidden for
long are rare. We therefore build a benchmark in the BEHAVIOR-1K
simulator~\cite{li2024behavior1k}, in which a robot puts objects into a container and
closes it, so the objects stay completely hidden for long periods. Our method sets a new state of the art on the full TAPVid-3D benchmark on
both visible and occluded points, and on BEHAVIOR-1K it reaches $3.5\times$ the accuracy of the
best baseline on occluded points.

In summary, our contributions are as follows:
\begin{itemize}
  \item A new {3D} point tracker with learned spatial attention distributions that adaptively guide neighborhood aggregation around each tracked point.
  \item A new benchmark and new metrics for tracking through occlusion: we propose the BEHAVIOR-1K benchmark that contains long occlusions of objects with exact {3D} ground truth at every frame. And the proposed metrics 
        score {3D} point tracking on occluded points.
  \item %
  We score existing {3D}
        trackers and {4D} reconstruction models on the occluded points of TAPVid-3D,
        Dynamic Replica, and BEHAVIOR-1K under the same geometry. All of them are far less
        accurate on hidden points than on visible ones. Our tracker is best on occluded points
        on every benchmark, with a $3.5\times$ accuracy increase compared to the best baseline on BEHAVIOR-1K.
\end{itemize}

\section{Related Work}
\label{sec:related}

\noindent \textbf{{2D} point tracking.}
Unlike object trackers~\cite{kim2015mht,bewley2016sort,zhou2020centertrack,zhang2022bytetrack,zhao2022tracking},
which follow whole objects,
a {2D} point tracker follows a single query pixel and estimates its image position and
visibility in every frame of a video. PIPs~\cite{harley2022pips} revisits particle video with iterative
multi-frame refinement over dense cost maps, and TAPIR~\cite{doersch2023tapir} combines
per-frame matching with temporal refinement. CoTracker~\cite{karaev2024cotracker} tracks
many points jointly with a transformer, which lets it follow points through occlusion,
and CoTracker3~\cite{cotracker3} simplifies this design and trains on pseudo-labelled real
videos. LocoTrack~\cite{cho2024locotrack} matches with local {4D} correlation, and
AllTracker~\cite{harley2025alltracker} estimates dense correspondence from the query
frame to every other frame. A {2D} track can be lifted to {3D} with a depth map while the
point is visible. Once the point is occluded, however, the depth map only records the
surface in front of it, so the depth of the point itself is unavailable and its {3D}
position cannot be recovered.

\noindent \textbf{{3D} point tracking}
 avoids this lifting step by estimating trajectories in {3D} directly.
SpatialTracker~\cite{spatialtracker} lifts pixels with monocular depth into per-frame
triplanes and regularizes tracks with an as-rigid-as-possible constraint.
DELTA~\cite{delta} tracks every pixel in {3D} with global-local attention at low
resolution and a learned upsampler. DELTAv2~\cite{deltav2} accelerates it by tracking
a sparse subset first and densifying it progressively. TAPIP3D~\cite{zhang2025tapip3d} lifts video
features into a camera-stabilized {3D} feature cloud and replaces {2D} correlation
windows with {3D} neighborhood attention. SpatialTracker-v2~\cite{spatrackv2} learns
depth, camera pose, and tracks jointly in one feed-forward model. 
TrackEverything~\cite{trackeverything} tracks in world coordinates and merges co-located
tracks at window boundaries in order to scale to long videos. %
ReLift~\cite{singer2026relift} lifts {2D} tracks to 3D while 
repairing and completing them in {3D} with a trajectory corrector. These are all orthogonal to our contribution that %
extends {3D}
neighborhood attention with a spatial density distribution.%

\noindent \textbf{Feed-forward {4D} reconstruction} methods predict the geometry and motion of a dynamic scene, with {3D} tracks one of their outputs. D4RT~\cite{d4rt} encodes the
video with one transformer and decodes the {3D} position of any pixel at any time
through independent queries. Point4D~\cite{point4d} extends these queries from {2D} to
{3D}, which decouples trajectory prediction from image-plane visibility and lets
predicted points be re-queried across chunks of long videos. Any4D~\cite{karhade2025any4d}
predicts metric-scale per-pixel geometry and motion for multiple frames, and
V-DPM~\cite{sucar2026vdpm} adapts VGGT~\cite{wang2025vggt} to predict dynamic point maps
for video.

\noindent \textbf{Object permanence.}
Tracking objects through occlusion has been studied at the level of whole objects:
trackers learn to localize an object while it is hidden~\cite{tokmakov2021permatrack} or
contained by another object~\cite{vanhoorick2023tcow}. For points, the {3D} trackers and
{4D} reconstruction methods above are evaluated mainly on visible trajectories, so how
well they keep a point while it is hidden is rarely measured. During occlusion
the point is not observed, and its {3D} position has to be inferred from the rest of its
trajectory and the surrounding scene. TAPVid-3D~\cite{tapvid3d} provides ground truth for
occluded points, but its standard metrics score only visible frames, and most of its
occluded points are static background or are hidden only briefly. We extend its metrics
to occluded points: AJ$_\text{occ}$ and APD$_\text{occ}$ score every occluded point-frame
with the same thresholds as visible ones, so the two are directly comparable. We also
build a benchmark of long, complete occlusions of objects.
\section{Method}
\label{sec:method}

\begin{figure}[t]
  \centering
  \includegraphics[width=\linewidth]{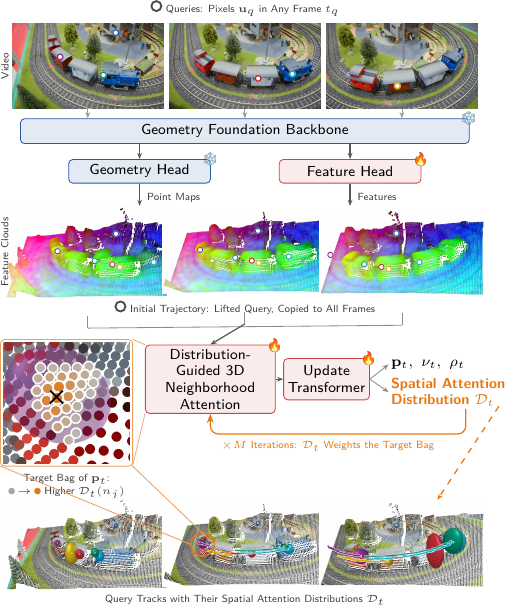}
  \vspace{-3.5mm}
  \caption{\textbf{Overview.} A frozen geometry foundation backbone outputs pointmaps and we extract features of each point via a trainable
  feature head from the backbone, which form a feature cloud per frame. A query can be a pixel at any
  frame (circles, top). Each query pixel is lifted to {3D} in its frame and copied to all frames as the
  initial trajectory (circles on the feature clouds). Our main contribution is in the track refinement stage, where each refinement
  iteration applies distribution-guided {3D} neighborhood attention and the update transformer, which predicts
  position, visibility, dynamic probability, and spatial attention distribution. Bottom: spatial attention distributions
  of six tracks at three frames. Left: in the next iteration, the spatial attention distribution
  reweights the target bag of the distribution-guided {3D} neighborhood attention.}
  \label{fig:pipeline}
\vskip -0.15in
\end{figure}

Given an RGB video $\{\mathbf{I}_t\}_{t=1}^{S}$ of $S$ frames, and  $N$
query points, where each query $q$ is a pixel $\mathbf{u}_q$ in frame $t_q$, our model
predicts four outputs for each query $q$ and frame $t$: the 3D position
$\mathbf{p}^q_t \in \mathbb{R}^3$ in world coordinates, its visibility
$\nu^q_t \in [0,1]$, the probability $\rho^q_t \in [0,1]$ of the point being dynamic, and a
\emph{spatial attention distribution} $\mathcal{D}^q_t$ over {3D} space around $\mathbf{p}^q_t$. The
architecture is illustrated in \cref{fig:pipeline}. The scene geometry and the image features come from a geometry foundation model, and together form a world-coordinate feature cloud for each frame (\cref{sec:method:backbone}).
Each query starts from an initial 3D trajectory: we look up the 3D point of its pixel in the point map of its query frame, $\mathbf{X}_{t_q}(\mathbf{u}_q)$, and copy it to all frames.
A transformer refines this trajectory over several iterations
(\cref{sec:method:refine}). In each iteration, 3D neighborhood attention gathers features
local to the current estimates from the feature clouds, guided by the spatial densities of
the previous iteration (\cref{sec:method:n2n}), and the transformer updates all four
outputs.

\subsection{Geometry and encoder}
\label{sec:method:backbone}

\noindent \textbf{Feed-forward visual geometry.}
Feed-forward reconstruction
models~\cite{wang2025vggt,wang2025pi3,keetha2025mapanything,lin2025da3,wang2026vggtomega}
recover cameras and depth for all frames of a video in a single forward pass. Their ViT
backbone $E$ interleaves attention within each frame and attention across frames, and
outputs, for every frame $t \in \{1, \dots, S\}$, a set of patch tokens $\mathbf{Z}_t$
and a camera token $\mathbf{c}_t$. 
A DPT head~\cite{ranftl2021dpt} maps $\mathbf{Z}_t$ to the depth map $\mathbf{d}_t$, and a camera head estimates the camera pose $\mathbf{C}_t$ from $\mathbf{c}_t$.
We use VGGT-$\Omega$~\cite{wang2026vggtomega} and unproject
each depth map $\mathbf{d}_t$ with its camera $\mathbf{C}_t$ into a point map
$\mathbf{X}_t$ that stores a 3D point in world coordinates for every pixel.

\noindent \textbf{Feature extractor.}
The same frozen backbone $E$ also serves as our feature extractor. Since $E$ attends
across the whole video, its patch tokens encode per-frame appearance together with
scene-level geometric context. A DPT upsampler~\cite{ranftl2021dpt} turns the patch
tokens $\mathbf{Z} = \{\mathbf{Z}_t\}_{t=1}^{S}$ into dense $D'$-channel features at
$1/4$ of the image resolution:
\begin{equation}
  \mathbf{F}' = \mathrm{DPT}(\mathbf{Z}).
  \label{eq:fusion}
\end{equation}
To add fine image detail, a lightweight CNN~\cite{cotracker3} encodes each RGB
frame $\mathbf{I}_t$, and its output is concatenated with $\mathbf{F}'$ and projected to the final
$D$-channel features $\mathbf{F}_t$.
We pair each feature with the 3D position from the point map, downsampled to the same
resolution. Each frame thus becomes a feature cloud with one point per feature.

\subsection{Trajectory refinement}
\label{sec:method:refine}

\noindent \textbf{Initialization.}
Denote $\mathbf{p}^{(m)}_t$ for the estimate in frame $t$ after iteration $m$, each query pixel is lifted to {3D} with the point map of its query frame, and the
initial trajectory copies this point to all frames,
$\mathbf{p}^{(0)}_t = \mathbf{X}_{t_q}(\mathbf{u}_q)$; the visibility and dynamic logits
start at zero.

\noindent \textbf{3D neighborhood attention.}
Following TAPIP3D~\cite{zhang2025tapip3d}, at iteration $m+1$ the $J$ nearest {3D}
neighbors of the query point in its query frame form a \emph{query bag}
$\mathcal{Q} = \{\mathbf{h}_i\}_{i=1}^{J}$, and the $J$ nearest neighbors $\mathbf{n}_j$ of
the estimate $\mathbf{p}^{(m)}_t$ in frame $t$ form a \emph{target bag}
$\mathcal{T}_t = \{\mathbf{e}_j\}_{j=1}^{J}$, where $\mathbf{h}_i$ and $\mathbf{e}_j$ are
their tokens. Cross-attention between the two bags gives the neighborhood feature
\begin{equation}
  \mathbf{f}_t = \operatorname{Pool}\big(\operatorname{CA}(\mathcal{Q}, \mathcal{T}_t)\big)
               + \operatorname{Pool}\big(\operatorname{CA}(\mathcal{T}_t, \mathcal{Q})\big) 
               ,
  \label{eq:nbr_feature}
\end{equation}
where $\operatorname{CA}(\mathcal{A}, \mathcal{B})$ lets every token of bag $\mathcal{A}$
attend to bag $\mathcal{B}$, and $\operatorname{Pool}$ pools a
bag by attention from a learned readout token.
TAPIP3D repeats this attention over a four-level pyramid of feature clouds to widen the
receptive field. Since the VGGT-$\Omega$ features already encode global context, we run it
once, at $1/4$ of the image resolution.

\noindent \textbf{Update transformer.}
From now  we drop
the query index $q$ to simplify notations. Each token combines the neighborhood feature with the state of the trajectory at iteration $m$:
\begin{equation}
  \boldsymbol{\tau}_t = \big[\mathbf{f}_t,\, \phi(\mathbf{p}_t - \mathbf{p}_{t-1},\, \mathbf{p}_{t+1} - \mathbf{p}_t,\, \Pi_t\mathbf{p}_t),\, \boldsymbol{\ell}_t\big],
\label{eq:token}
\end{equation}
where $\phi$ is a Fourier embedding, $\Pi_t$ gives pixel coordinates in frame $t$, and
$\boldsymbol{\ell}_t = (\ell^{\nu}_t, \ell^{\rho}_t)$ holds the visibility $\nu_t = \sigma(\ell^{\nu}_t)$  and dynamic
logits $\rho_t = \sigma(\ell^{\rho}_t)$. The transformer
$\Phi$ attends across frames and, through proxy tokens, across
tracks~\cite{cotracker3,zhang2025tapip3d}; linear heads on its output
$\mathbf{y}_t$ predict the spatial attention distribution (\cref{sec:method:n2n}) and the
updates
\begin{equation}
  \mathbf{p}^{(m+1)}_t = \mathbf{p}^{(m)}_t + \Delta\mathbf{p}_t, \qquad
  \boldsymbol{\ell}^{(m+1)}_t = \boldsymbol{\ell}^{(m)}_t + \Delta\boldsymbol{\ell}_t.
  \label{eq:update}
\end{equation}
The output is the estimate after $M$ iterations.

\subsection{Spatial attention distribution}
\label{sec:method:n2n}

\noindent \textbf{Motivation.}
{3D} neighborhood attention~\cite{zhang2025tapip3d} updates a track by attending to the
points around its current estimate and weighting them by learned feature similarity. However, the appearance similarity and proximity are compounded in this attention formulation. 
The
attention must learn by itself how strongly to favor nearby points.
When the
point is visible, the network can mostly resort to having high attention on matched appearance features. %
Under occlusion, however, %
feature similarity provides no reliable cue for selecting among them, and learned attention may instead turn to proximity instead. However, it might be unclear which points should be attended to, especially when appearance becomes unreliable. %

Traditional Kalman filters maintain and update a Gaussian distribution as a spatial prior of the tracked point. Inspired by this,
we let the tracker predict such a belief explicitly: Alongside the position, it predicts a
\emph{spatial attention distribution}, a distribution over {3D} space centered on the
current estimate, whose extent and shape are predicted per point and per frame. In the next
refinement iteration, this distribution weights the neighbors in the attention, so that
each neighbor counts according to both its feature similarity and how likely the point is
in the spatial attention distribution. %
This distribution has no loss of its own and is learned only through its effect
on attention.%

\noindent \textbf{Spatial attention distribution.}
For every track and every frame $t$, our tracker
predicts a probability distribution over {3D} space, the spatial attention distribution
$\mathcal{D}_t$. We model it as a Gaussian centred on the estimate $\mathbf{p}_t$:
\begin{equation}
  \mathcal{D}_t(\mathbf{x}) = \mathcal{N}\big(\mathbf{x};\, \mathbf{p}_t,\, \boldsymbol{\Sigma}_t\big),
  \label{eq:density}
\end{equation}
where $\boldsymbol{\Sigma}_t \in \mathbb{R}^{3\times3}$ is its covariance. The covariance is predicted by an MLP
head from the output feature $\mathbf{y}_t$ of the update transformer.

\noindent \textbf{Distribution-guided 3D neighborhood attention.}
We use the distribution in the next iteration, in the cross-attention
$\operatorname{CA}(\mathcal{Q}, \mathcal{T}_t)$ of \cref{eq:nbr_feature}, where the query bag
attends to the target bag. At iteration $m+1$, we add the log-density of
$\mathcal{D}^{(m)}_t$ at each target-bag neighbor $\mathbf{n}_j$ to the logit with which the
query-bag token $\mathbf{h}_i$ attends to it:
\begin{equation}
  \hat{a}_{ij} = \frac{(\Psi_Q \mathbf{h}_i)^{\top} (\Psi_K \mathbf{e}_j)}{\sqrt{D}}
               + \log \mathcal{D}^{(m)}_t(\mathbf{n}_j),
  \label{eq:density_logit}
\end{equation}
where the first term is the matching score of standard neighborhood attention, with query
and key projections $\Psi_Q$ and $\Psi_K$. The added term does not depend on
appearance, and since the softmax over $j$ ignores a constant offset, only its relative
values across the neighbors matter: neighbors where the distribution is high receive more
attention.

\subsection{Implementation details}
\label{sec:method:loss}

\noindent \textbf{Supervision.}
We supervise the predicted {3D} trajectories of every refinement iteration with an L2 loss
against the ground truth, with weights that decay by a factor of $0.8$ toward earlier
iterations. Visibility and the static/dynamic label are each trained with a binary
cross-entropy loss.

\noindent \textbf{Training recipe.}
We train on a mixture of 9 datasets with 3D point-track annotations. Seven are
synthetic: Syn4D~\cite{jiang2026syn4d}, Kubric~\cite{greff2022kubric,zhang2025tapip3d}, Kubric-CoTracker3~\cite{cotracker3},
Kubric-4D~\cite{vanhoorick2024gcd}, ParallelDomain-4D~\cite{vanhoorick2024gcd},
BEHAVIOR-1K~\cite{li2024behavior1k}, and Spring~\cite{mehl2023spring}. Two are real:
HOI4D~\cite{liu2022hoi4d} and HOT3D~\cite{banerjee2025hot3d}. We clean the annotations and exclude datasets with
low-quality tracks, such as PointOdyssey~\cite{zheng2023pointodyssey}, Virtual KITTI
2~\cite{cabon2020vkitti2}, and Stereo4D~\cite{jin2025stereo4d}. Details of the data are
given in the supplementary material. During training, the model
uses the ground-truth depth and cameras of each dataset. Point clouds are normalized
following DUSt3R~\cite{wang2024dust3r}. Following
TAPIP3D~\cite{zhang2025tapip3d}, we apply time reversal, horizontal and vertical flips,
depth blur, erasing, and camera trajectory augmentation. We train on 64 H100 GPUs on 10.7M clips in total,
using AdamW~\cite{loshchilov2019adamw} with a learning
rate of $5\times10^{-4}$, a linear warmup over the first 0.6M clips, cosine decay to $10^{-6}$, weight decay
$5\times10^{-4}$, bf16 mixed precision, and $M = 4$ refinement iterations. A clip has 16 to
48 frames with 512 tracked points. We train with sliding windows so that the tracker can run
online: each clip is split into three windows with $50\%$ overlap, so a 48-frame clip gives
three 24-frame windows, and each window after the first is initialized from the previous one.
\section{Experiments}
\label{sec:exp}

\TabTapvidVis
\TabTapvidOcc

\begin{figure*}[t]
  \centering
  \includegraphics[width=0.98\textwidth]{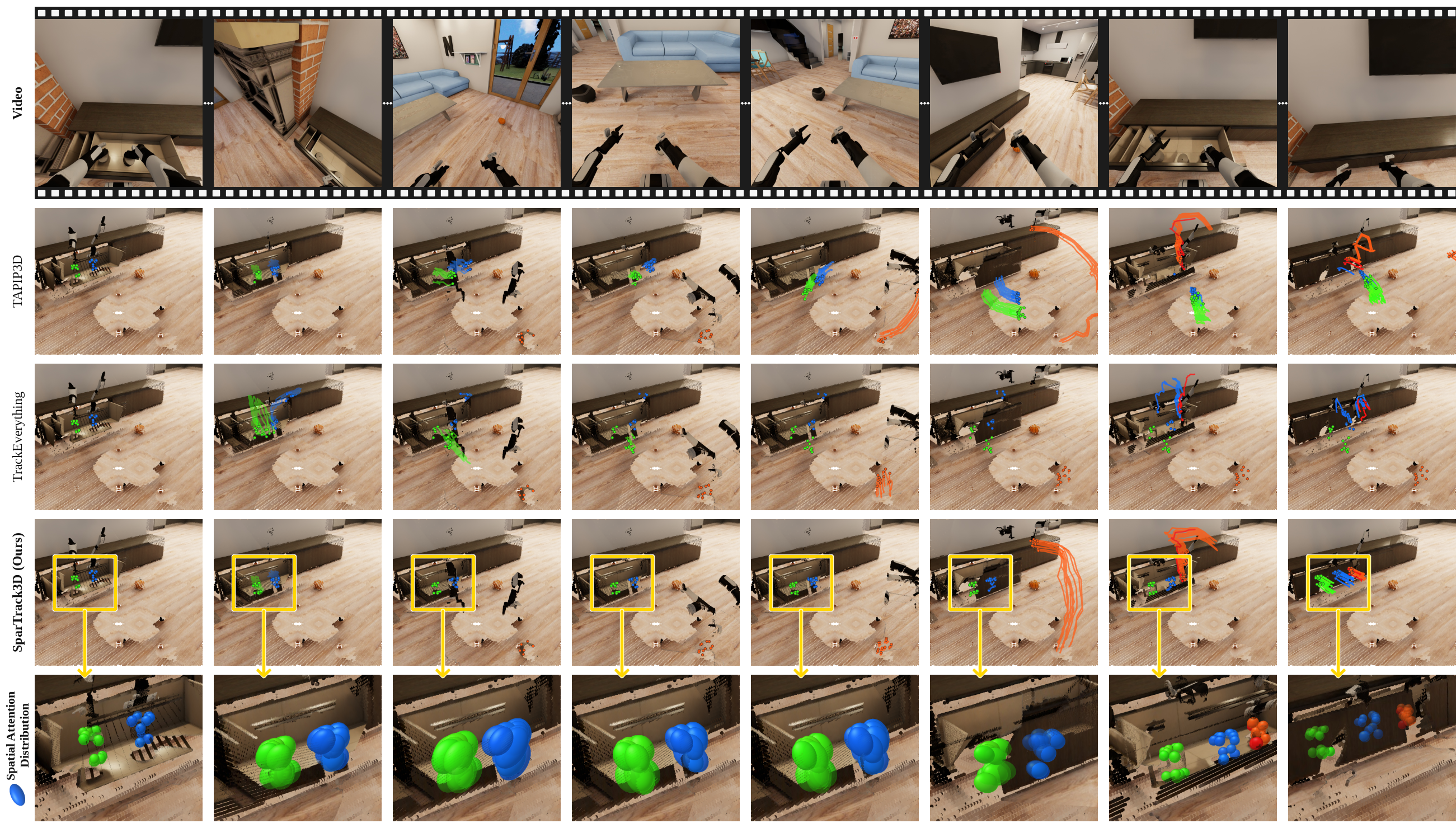}
  \vspace{-2.5mm}
  \caption{\textbf{Qualitative results on BEHAVIOR-1K.} A robot puts objects into a drawer,
  turns away, and later turns back to close the drawer, which hides the objects. Top: input
  frames. Below: {3D} tracks of points on the objects, drawn over the scene point cloud. Once
  the objects are out of view, the TAPIP3D and TrackEverything tracks (green and blue) drift
  out of the drawer, while the \method{} tracks stay inside it. Bottom: close-ups of the
  drawer showing the spatial attention distribution that \method{} predicts for each point,
  a {3D} Gaussian around the estimate that weights the nearby points used by its
  neighborhood attention.}
  \label{fig:b1k_qual}
  \vspace{-3.0mm}
\end{figure*}

\subsection{Benchmarks and metrics}
\label{sec:bench}

\noindent \textbf{Existing benchmarks.} 
We evaluate on all $4{,}419$ videos of the full split of TAPVid-3D~\cite{tapvid3d}, the standard {3D}
point tracking benchmark, which spans three datasets: Aria Digital Twin (ADT), $1{,}906$
egocentric indoor videos of $300$ frames; DriveTrack, $2{,}407$ driving videos of $25$ to
$300$ frames; and Panoptic Studio (PStudio), $106$ multi-camera laboratory videos of
$150$ frames. We also evaluate on Dynamic
Replica~\cite{karaev2023dynamicstereo}, synthetic videos of articulated and deforming
objects, using the $20$ validation videos of $300$ frames; Dynamic Replica is not part
of our training data.

\noindent \textbf{BEHAVIOR-1K occlusion benchmark.}
These benchmarks contain occluded trajectories, but long, complete occlusions of moving
objects are rare in them: the ADT videos show largely static indoor scenes, and on
PStudio and DriveTrack few tracks stay hidden for long. We therefore build a benchmark in
the BEHAVIOR-1K
simulator~\cite{li2024behavior1k}: a robot puts objects into a container, such as a
fridge, washer, or car trunk, and closes it, which hides the objects entirely. It has
$140$ videos of $44$ to $941$ frames over $15$ tasks and $7$ container types, with
ground-truth depth, cameras, and {3D} tracks on the manipulated objects. The tracked
points are visible in only $34\%$ of the point-frames, and the simulator gives the exact
{3D} position of every hidden point.

\noindent \textbf{TAPVid-3D metrics.}
We use the {3D} metrics of TAPVid-3D~\cite{tapvid3d}. A point is correctly located if its {3D} error is below a depth-adaptive
threshold, obtained by unprojecting $\{1,2,4,8,16\}$~px at the depth of
the point, and scores are averaged over the thresholds. Following
TrackEverything~\cite{trackeverything}, we mark these point-wise metrics with~-P.
\textbf{\mbox{APD-P}} is the fraction of ground-truth-visible points that are correctly
located. \textbf{\mbox{AJ-P}} credits a point only when it is both correctly located and
predicted as visible. \textbf{OA} is the accuracy of the visible/occluded prediction
over all point-frames.

\noindent \textbf{Occluded-point metrics.}
\mbox{APD-P} and \mbox{AJ-P} score position only on ground-truth-visible frames, so
neither tells where a tracker places a point while it is hidden. We therefore propose two
metrics that extend them to occluded points: \textbf{\mbox{APD$_\text{occ}$-P}} and
\textbf{\mbox{AJ$_\text{occ}$-P}} compute \mbox{APD-P} and \mbox{AJ-P} on the
ground-truth-occluded point-frames, with the same thresholds as on visible frames, and
measure whether the prediction stays on the point through occlusion. On BEHAVIOR-1K, these
point-frames make up $66\%$ of the benchmark.

\noindent \textbf{Scene-normalized metrics.}
The {-P} thresholds grow with depth, so they do not score the {3D} error itself. We
therefore also report \mbox{AJ-N}, \mbox{APD-N}, \mbox{AJ$_\text{occ}$-N}, and
\mbox{APD$_\text{occ}$-N}, which apply the thresholds
$\{0.01, 0.02, 0.04, 0.08, 0.16\}$ to the {3D} error after normalizing it by the scene
scale, the mean distance of the ground-truth visible points to the first camera. The supplementary material gives the exact definitions of all metrics.

\subsection{Baselines and protocol}
\label{sec:exp:overview}

\noindent \textbf{Baselines.}
We compare against three groups of methods.
\textbf{{2D} tracking:} CoTracker3~\cite{cotracker3}, whose trajectories we lift to {3D}
with the depth map. \textbf{{3D} tracking:} SpatialTracker~\cite{spatialtracker},
SpatialTracker-v2~\cite{spatrackv2}, DELTA~\cite{delta}, DELTAv2~\cite{deltav2},
TAPIP3D~\cite{zhang2025tapip3d}, TrackEverything~\cite{trackeverything}, 
and
ReLift~\cite{singer2026relift}.
\textbf{Feed-forward {4D} reconstruction:}
Point4D~\cite{point4d}, Any4D~\cite{karhade2025any4d}, V-DPM~\cite{sucar2026vdpm},
and D4RT~\cite{d4rt}. D4RT has no public code or weights, so we report the short-clip
numbers from its paper.

\noindent \textbf{Geometry and evaluation protocol.}
Most {3D} trackers take externally estimated depth and camera poses, so a fair comparison
must control for the geometry. We therefore evaluate every method on the same
VGGT-$\Omega$~\cite{wang2026vggtomega} geometry whenever possible, which isolates the
tracker from the geometry. Methods that estimate their own geometry, SpatialTracker-v2 and
the {4D} reconstruction models, are also reported with it (native). On Dynamic
Replica and BEHAVIOR-1K, which provide ground-truth geometry, we also evaluate every method
with it.

On TAPVid-3D, prior dense trackers and {4D} reconstruction models use different
evaluation protocols, mostly on short clips or subsets: D4RT~\cite{d4rt} uses
$48$-frame clips, TrackEverything~\cite{trackeverything} the minival split ($50$ videos
per dataset), 
Any4D~\cite{karhade2025any4d} the first $64$
frames of $50$ PStudio and DriveTrack videos, and ReLift~\cite{singer2026relift} the
first $84$ frames of ADT and PStudio videos. Their numbers are therefore not directly
comparable. Our main results use all videos of the full split at full length. For
comparison with them, the supplementary material also reports results on the
first $48$ frames of the minival split. Any4D, V-DPM, D4RT, and ReLift appear only in this
short-clip comparison: none of them links point tracks across windows, and their own papers use them on single windows of at most 64, about 50, and 84 frames, respectively. TrackEverything~\cite{trackeverything} also reports that Any4D and V-DPM cannot run on
full-length videos.

\subsection{Results on All TAPVid-3D videos at full length}
\label{sec:exp:tapvid}

\noindent \textbf{Visible points.}
\cref{tab:tapvid3d} reports the results on visible points. \method{} achieves the best
average on all four position metrics, with $28.2$ AJ-P and $38.1$ APD-P against $25.8$
and $36.1$ for the strongest baseline, TAPIP3D. It ranks first on ADT and DriveTrack on all metrics except AJ-N and OA on DriveTrack, and
second on PStudio behind SpatialTracker-v2, which estimates its own geometry. Under the
scene-normalized metrics, \method{} is also best on average, with $55.3$ AJ-N and $70.0$
APD-N. Its OA of $90.0$ is second to the $90.6$ of SpatialTracker-v2. The SpatialTracker-v2
row gives the numbers from its paper, with its own geometry, which do not include the -N
metrics, since we could not obtain reasonable results from its released code on full-length
videos; on the short clips in the supplementary material, we run it ourselves.

\noindent \textbf{Occluded points.}
\cref{tab:tapvid3d_occ} evaluates the same trajectories on occluded frames. All methods lose most of their accuracy: the best AJ$_\text{occ}$-P is
$11.2$, against $28.2$ on visible points. \method{} is best on every average, with
$11.2$ AJ$_\text{occ}$-P and $29.8$ AJ$_\text{occ}$-N, compared with $9.6$ and $26.4$ for
TrackEverything and $7.3$ and $20.7$ for TAPIP3D. Relative to TAPIP3D, the gain on
occluded points ($+53\%$ AJ$_\text{occ}$-P) is much larger than on visible points ($+9\%$
AJ-P). CoTracker3, competitive on visible points, cannot be scored here, since
lifting a {2D} track gives no depth for an occluded point.

\subsection{Tracking through complete occlusion}
\label{sec:exp:b1k}

\TabBehavior

On BEHAVIOR-1K (\cref{sec:bench}), the objects stay inside a closed container for long
periods, and $66\%$ of the point-frames are occluded. We compare with CoTracker3, SpatialTracker-v2,
TAPIP3D, TrackEverything, and Point4D under ground-truth geometry, which isolates tracking, and
under VGGT-$\Omega$ geometry (\cref{tab:b1k}).

With ground-truth geometry, \method{} reaches $59.5$ AJ-P on visible points, against at
most $34.6$ for the baselines, and $3.5\times$ the best baseline on occluded points:
$42.7$ against $12.2$ AJ$_\text{occ}$-P, and $59.9$ against $22.7$ APD$_\text{occ}$-P.

\cref{fig:b1k_qual} shows an example. While the objects are visible, all methods follow them. Once they are out of view or hidden, the baseline tracks drift out of the drawer, while the \method{} tracks stay inside it.

The full \method{} model is trained with the BEHAVIOR-1K training split, whose videos are disjoint
from the evaluation videos; none of the baselines is trained on BEHAVIOR-1K. We therefore
also report \method{} trained on Kubric alone, the same training data as TAPIP3D. With ground-truth geometry, it already
outperforms every baseline, with $14.9$ AJ$_\text{occ}$-P against $12.2$, although it is
trained on a single dataset and SpatialTracker-v2, Point4D, and TrackEverything on $17$,
$12$, and $3$ (\cref{tab:b1k}).

With VGGT-$\Omega$ geometry, every method drops sharply, so much remaining error
comes from the estimated geometry. \method{} still leads on every metric, with $13.6$
AJ$_\text{occ}$-P against $6.4$ for TrackEverything, the best baseline.

\subsection{Results on Dynamic Replica}
\label{sec:exp:dynrep}

\TabDynRep

\cref{tab:dynrep} reports Dynamic Replica under ground-truth and VGGT-$\Omega$ geometry.
Dynamic Replica is not in our training data, while TrackEverything and Point4D train on it. With ground-truth geometry, \method{} is best on every metric except
AJ$_\text{occ}$-N, with $63.5$ AJ-P against $58.5$ for TrackEverything, the best baseline,
and $37.2$ against $33.7$ AJ$_\text{occ}$-P on occluded points; TrackEverything is ahead
on AJ$_\text{occ}$-N, with $52.0$ against $51.3$. With VGGT-$\Omega$ geometry, all
methods drop sharply and the margins narrow. \method{} still leads on AJ-P, with $20.9$
against $19.6$, and on AJ$_\text{occ}$-P, with $8.7$ against $8.3$, while TrackEverything
is slightly ahead on AJ$_\text{occ}$-N and APD$_\text{occ}$-N. \method{} trained on Kubric
alone, the training data of TAPIP3D, already has the best AJ-P and APD-P of all baselines
with ground-truth geometry; TrackEverything stays ahead on occluded points.

\subsection{Ablation study}
\label{sec:exp:ablation}

\TabAblation

Due to limited compute, we train the ablation variants on Kubric~\cite{greff2022kubric}
only, TAPIP3D's~\cite{zhang2025tapip3d} training data, and evaluate them on BEHAVIOR-1K and Dynamic Replica,
where both ground-truth and VGGT-$\Omega$ geometry are available (\cref{tab:ablation}).

\noindent \textbf{Spatial attention distribution.}
Learning the spatial attention distribution mainly improves occluded points. With
ground-truth geometry, it raises AJ$_\text{occ}$-P from $11.0$ to $14.9$ on BEHAVIOR-1K and
from $25.8$ to $28.4$ on Dynamic Replica, while AJ-P on visible points rises by only $1.0$
and $2.0$. We attribute this to occluded points having no appearance of their own to
match, so they depend more on the surrounding scene. With VGGT-$\Omega$ geometry, the
gains shrink, but AJ$_\text{occ}$-P still improves on both datasets.

\noindent \textbf{At test time.}
Removing the distribution from the attention at test time keeps most of the gain, with
$14.5$ against $11.0$ AJ$_\text{occ}$-P on BEHAVIOR-1K and $27.6$ against $25.8$ on
Dynamic Replica with ground-truth geometry.
Since the distribution has no loss of its own,
it acts only through the attention; at test time, the two models then differ only in their
weights, so the gain comes mainly from training with the distribution-weighted attention,
which changes the features and updates the tracker learns.
Using it at test time adds a further
gain, up to $0.8$ AJ$_\text{occ}$-P on Dynamic Replica.

\begin{figure}[t]
  \centering
  \includegraphics[width=\linewidth]{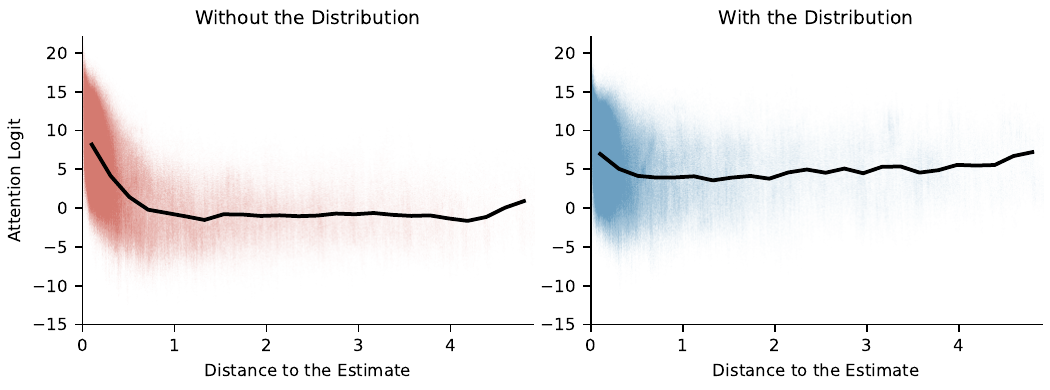}
  \vspace{-6.5mm}
  \caption{\textbf{The attention logit against the distance to the estimate}, on all occluded BEHAVIOR-1K frames. Each point is one target-bag neighbor; black line: the mean logit at each distance.}
  \label{fig:logit_distance}
  \vspace{-3.5mm}
\end{figure}

\noindent \textbf{How does the spatial attention distribution help.} 
To study the effect of the spatial attention distribution more closely, we look at the occluded frames of BEHAVIOR-1K and at the attention logits of each target-bag neighbor: $(\Psi_Q \mathbf{h}_i)^{\top} (\Psi_K \mathbf{e}_j)$ from eq.~(\ref{eq:density_logit}), averaged over the attention heads and over the query-bag tokens that attend to it, which is what the attention uses before the distribution is added. We ask how much this depends on the location of the neighbors. We compare, over every occluded point-frame and refinement iteration, the logit of each neighbor with its distance to the estimate (\cref{fig:logit_distance}). Without the distribution, the mean logit falls from $8$ to about $-1$ within the first unit of distance; with the distribution, it falls only to about $4$ and then stays flat, so distant neighbors reach logits as high as nearby ones.
We can conclude that without the distribution, the attention logit is the only thing the tracker can use to select nearby points. Location is therefore mixed into the appearance matching into a single score. %
When the point is hidden, no neighbor is related to it, so the appearance part of the score is not indicative. The attention logit is then mostly based on distance, leading the track to keep drifting when the point is hidden. %
The spatial attention distribution provides a cleaner separation, allowing the regular attention logit to focus more on appearance matching while leaving the spatial prior aside. This separation might be why we can even disable the spatial attention distribution during testing, and still obtain relatively good results.

\noindent \textbf{Geometry.}
\method{} improves with better geometry. \cref{tab:geometry} runs it on
TAPVid-3D with two geometry sources: the MegaSaM~\cite{megasam} geometry used by TAPIP3D~\cite{zhang2025tapip3d}, and VGGT-$\Omega$. VGGT-$\Omega$ geometry improves every metric, with $28.2$ against
$19.8$ AJ-P on visible points and $11.2$ against $8.0$ AJ$_\text{occ}$-P on occluded points. The same trend holds on
BEHAVIOR-1K and Dynamic Replica, where ground-truth geometry is available: replacing
VGGT-$\Omega$ with it raises AJ-P from $18.6$ to $59.5$ and from $20.9$ to $63.5$, and
AJ$_\text{occ}$-P from $13.6$ to $42.7$ and from $8.7$ to $37.2$
(\cref{tab:b1k,tab:dynrep}).

\TabGeometry

\noindent \textbf{Training data.}
Training on our full data mixture instead of Kubric alone raises AJ$_\text{occ}$-P with
ground-truth geometry from $28.4$ to $37.2$ on Dynamic Replica (\cref{tab:dynrep}) and from
$14.9$ to $42.7$ on BEHAVIOR-1K (\cref{tab:b1k}).
\section{Conclusion}
\label{sec:conclusion}

We studied {3D} point tracking through occlusion, where current trackers lose track and
current benchmarks do not notice. Besides a {3D} point, our tracker outputs a spatial
distribution for every point and frame, which shows the region of {3D} space the tracker
focuses on and guides {3D} neighborhood attention in the next refinement iteration. To
measure persistence, we evaluate positions on occluded frames and introduce a
BEHAVIOR-1K benchmark with long, complete occlusions. Our method achieves
state-of-the-art results on TAPVid-3D, Dynamic Replica, and BEHAVIOR-1K, with the
largest gains on occluded points. We hope these metrics and the benchmark make
persistence a standard part of evaluating {3D} trackers.

\section{LLM Usage Statement}
In preparing this work, we used generative AI tools (Anthropic Claude) to assist with implementing and debugging
code, generating and refining figures, restructuring the tables, and editing the language and
improving the clarity of the presentation. We did not use these tools to produce experimental
results, fabricate or alter data, or determine the final scientific conclusions. The authors
reviewed, tested, and verified all AI-assisted code. We checked every AI-assisted figure and
table against the underlying data and reviewed and revised all AI-assisted text for accuracy,
clarity, and consistency with the work. The authors take full responsibility for the final
content of this paper, including all text, claims, code, figures, tables, and other artifacts
produced with the assistance of generative AI.
{
    \small
    \bibliographystyle{ieeenat_fullname}
    \bibliography{main}
}

\clearpage
\setcounter{page}{1}
\maketitlesupplementary
\appendix
\renewcommand{\topfraction}{0.9}\renewcommand{\textfraction}{0.07}\setcounter{topnumber}{3}
\raggedbottom

This supplementary material gives details of the training data, the evaluation protocol, and the metrics, together with further results, ablations, and qualitative examples. The project page (\href{https://mingqij.github.io/spartrack3d/}{mingqij.github.io/spartrack3d}) compares our method with the baselines on long, casual handheld phone recordings with many hidden objects. We plan to release the model.

\section{Training data}
\label{sec:supp:data}

We train on nine datasets. Seven are synthetic: Syn4D~\cite{jiang2026syn4d},
Kubric~\cite{greff2022kubric,zhang2025tapip3d}, Kubric-CoTracker3~\cite{cotracker3},
Kubric-4D~\cite{vanhoorick2024gcd}, ParallelDomain-4D~\cite{vanhoorick2024gcd},
BEHAVIOR-1K~\cite{li2024behavior1k} and Spring~\cite{mehl2023spring}. Two are real:
HOI4D~\cite{liu2022hoi4d} and HOT3D~\cite{banerjee2025hot3d}. \cref{tab:supp:mix} gives
the ratio of each.

\TabTrainingMix

\subsection{Building the tracks}

\noindent\textbf{Depth for real data.}
HOI4D is recorded with a depth sensor, but its depth is missing over the left and right
strips of the field of view and has holes elsewhere, and HOT3D carries no depth sensor at
all. For both we predict dense metric depth with Pi3X~\cite{wang2025pi3}, conditioned on
the RGB frames, the camera intrinsics and poses, and the sparse metric depth each dataset
does provide. For HOI4D that is its own sensor depth, with outliers filtered out. For
HOT3D it is the visible surface points of the annotated objects, which the per-frame
6DoF object poses place in the camera. These points matter because the tracks come from
those same poses, so conditioning on them puts the depth and the tracks on one scale.
HOI4D releases no camera poses, so Pi3X also predicts them. The synthetic datasets use
their rendered depth.

\noindent\textbf{Flow chained into long {3D} trajectories.}
ParallelDomain-4D and Spring do not come with point trajectories. ParallelDomain-4D
provides LiDAR scene flow projected into the camera, and Spring dense optical flow
together with stereo disparity and scene flow. We chain these frame-to-frame
correspondences offline into long {3D} trajectories, and seed a new set of points at every
frame, so that tracks are born throughout a clip rather than all in its first frame.
Chaining accumulates error, so we check a chained position against the depth of its frame
and filter out the tracks that disagree with it.

\subsection{Dataset cleaning}

\noindent\textbf{Syn4D.}
A depth-consistency audit of every clip, followed by a visual check, found $87$ sequences
with broken labels, and we remove them. In these sequences
the camera sits at or below the ground, its pose is frozen while the rendered view keeps
moving, it passes through the ground or a wall, a static camera loses the visibility of
static points with nothing occluding them, or points hidden on a surface are labelled
visible. We will release a list of the affected sequences.

\section{Evaluation protocol}
\label{sec:supp:protocol}

We follow the TAPVid-3D~\cite{tapvid3d} protocol and report its metrics in point-wise and
scene-normalized forms (\cref{sec:supp:metrics}). As in TAPIP3D~\cite{zhang2025tapip3d},
each query is tracked forward from its query frame; where a benchmark also scores earlier
frames, they come from a second pass on the time-reversed video. All methods are evaluated
this way. Point4D~\cite{point4d} is evaluated in its paper only on the points visible in the
first frame; we instead query all ground-truth points, as for the other methods. For SpatialTracker-v2~\cite{spatrackv2}, we could not obtain reasonable results from its
released code on the full-length TAPVid-3D videos: its evaluation code is incomplete, and our
run of its inference code on PStudio stays well below its paper ($18.4$ against $21.9$ AJ-P);
TrackEverything~\cite{trackeverything} also reports that it runs out of memory on full-length
ADT and DriveTrack videos. On TAPVid-3D we therefore report the numbers from its paper, which
lack the scene-normalized metrics.

\section{Occlusion statistics of the benchmarks}
\label{sec:supp:occstats}

Two things make a point harder to track: its whole object disappearing from view rather
than only part of it, and the object having moved at some time in the video rather than
never moving, like a wall or a floor.
\cref{tab:supp:occstats} measures how often each case occurs in each benchmark. We group the
tracks of a video by the object or surface they lie on: BEHAVIOR-1K and Dynamic Replica
provide object labels, ADT provides an instance segmentation that also separates walls,
floors, and furniture, every DriveTrack clip tracks one car, and in PStudio we separate the
people and the objects they hold, such as balls, bats, and rackets. We call a group dynamic if
it moves at any time in the video, and static otherwise. For
every frame we take the share of a group's tracks that are not visible, and count the
point-frames of groups that are fully or at least half hidden. On BEHAVIOR-1K,
$32.4\%$ of the point-frames belong to a dynamic object that has fully disappeared from
view, against at most $5.7\%$ on the other benchmarks.

\TabOccStats

\section{Metric definitions}
\label{sec:supp:metrics}

For a point-frame $i$, one query point at one evaluated frame, let $v_i \in \{0,1\}$ be
the ground-truth visibility, $\hat{v}_i \in \{0,1\}$ the predicted visibility, and
$c_{i,\delta} \in \{0,1\}$ whether the predicted {3D} position lies within $\delta$ of the
ground truth. Among the $N$ point-frames of a video, $\mathcal{V} = \{i : v_i = 1\}$ are the
ground-truth visible ones and $\mathcal{O} = \{i : v_i = 0\}$ the ground-truth occluded ones. $[\cdot]$ denotes the indicator, and
every metric except OA is averaged over five thresholds.

\noindent\textbf{APD and AJ.}
Both are computed on the ground-truth visible point-frames. APD is the fraction located within the
threshold, and AJ also requires the point to be predicted visible:
\begin{align}
  \text{APD}_\delta &= \frac{1}{|\mathcal{V}|} \sum_{i \in \mathcal{V}} c_{i,\delta},
  \label{eq:apd} \\
  \mathrm{TP}_\delta &= \sum_{i \in \mathcal{V}} \hat{v}_i\, c_{i,\delta},
  \label{eq:tpfn} \\
  \mathrm{FN}_\delta &= |\mathcal{V}| - \mathrm{TP}_\delta,
  \label{eq:fn} \\
  \mathrm{FP}_\delta &= \sum_{i \in \mathcal{O}} \hat{v}_i
     \;+\; \sum_{i \in \mathcal{V}} \hat{v}_i\,(1 - c_{i,\delta}),
  \label{eq:fp} \\
  \text{AJ}_\delta &= \frac{\mathrm{TP}_\delta}
     {\mathrm{TP}_\delta + \mathrm{FP}_\delta + \mathrm{FN}_\delta}.
  \label{eq:aj}
\end{align}
A true positive is a visible point-frame predicted visible and located within the
threshold. False positives are the point-frames predicted visible while occluded, and the
visible ones predicted visible but located outside the threshold; the latter also count as
false negatives.

\noindent\textbf{APD$_\text{occ}$ and AJ$_\text{occ}$.}
These apply the same definitions to the ground-truth occluded point-frames, with the predicted
occlusion $1 - \hat{v}_i$ in place of the predicted visibility:
\begin{align}
  \text{APD}_{\text{occ},\delta} &= \frac{1}{|\mathcal{O}|} \sum_{i \in \mathcal{O}} c_{i,\delta},
  \label{eq:apdocc} \\
  \mathrm{TP}_{\text{occ},\delta} &= \sum_{i \in \mathcal{O}} (1-\hat{v}_i)\, c_{i,\delta},
  \label{eq:tpfnocc} \\
  \mathrm{FN}_{\text{occ},\delta} &= |\mathcal{O}| - \mathrm{TP}_{\text{occ},\delta},
  \label{eq:fnocc} \\
  \mathrm{FP}_{\text{occ},\delta} &= \sum_{i \in \mathcal{V}} (1-\hat{v}_i)
     \;+\; \sum_{i \in \mathcal{O}} (1-\hat{v}_i)\,(1 - c_{i,\delta}),
  \label{eq:fpocc} \\
  \text{AJ}_{\text{occ},\delta} &= \frac{\mathrm{TP}_{\text{occ},\delta}}
     {\mathrm{TP}_{\text{occ},\delta} + \mathrm{FP}_{\text{occ},\delta}
      + \mathrm{FN}_{\text{occ},\delta}}.
  \label{eq:ajocc}
\end{align}
APD$_\text{occ}$ measures how well a point is located while it is occluded, and
AJ$_\text{occ}$ also requires it to be predicted occluded.

\noindent\textbf{OA.}
Occlusion accuracy is computed on all point-frames, without a distance threshold:
$\text{OA} = \frac{1}{N}\sum_{i=1}^{N} [\,\hat{v}_i = v_i\,]$.

\noindent\textbf{Thresholds.}
The point-wise metrics (-P) use the pixel thresholds $\{1,2,4,8,16\}$ unprojected at the
depth of each point. The scene-normalized metrics (-N) threshold the normalized {3D} error
$\lVert \mathbf{p} - \mathbf{p}^{\mathrm{gt}} \rVert / \bar{d}$ at $\delta \in \{0.01, 0.02,
0.04, 0.08, 0.16\}$, where $\bar{d}$ is the mean distance of the ground-truth visible
points of the video to its first camera. In both cases the predictions are first aligned to
the ground truth by a median scale.

\section{Short-clip evaluation}
\label{sec:supp:short}

\TabShortVis
\TabShortOcc

\cref{tab:supp:short,tab:supp:short_occ} report the evaluation on the first $48$ frames of each
video of the TAPVid-3D minival split ($50$ videos per dataset), the setting of prior dense {3D}
trackers. Besides the methods of the main paper, they include Any4D~\cite{karhade2025any4d},
V-DPM~\cite{sucar2026vdpm}, ReLift~\cite{singer2026relift} on top of
AllTracker~\cite{harley2025alltracker} and of CoWTracker~\cite{lai2026cowtracker}, and
D4RT~\cite{d4rt}. These are not in the main paper because they cannot be evaluated on the
full-length videos there. D4RT has no public code; its numbers are taken from its paper and
are not ranked.

On average, \method{} is the best of the ranked methods on all position metrics, on both
visible (\cref{tab:supp:short}) and occluded points (\cref{tab:supp:short_occ}).

\noindent\textbf{Tracking across windows.}
Any4D and V-DPM predict, within one window, where every pixel of a frame is in every frame
of that window. Their papers use a single window, of at most $64$ and about $50$ frames,
and TrackEverything~\cite{trackeverything} also reports that they cannot run on
full-length videos. A longer video has to be split into consecutive windows, and a track
can only be carried into the next window through a pixel at which the point is visible
there. A point that is not visible in any frame of the next window has no such pixel, so its
track ends. ReLift does have long tracks, since its {2D} tracker runs over the whole video,
but its corrector applies temporal attention over the whole track and is trained on clips of
at most $84$ frames, the length its paper evaluates on; full-length videos are far beyond
this length, so we evaluate it only in this setting.

\section{Further ablations}
\label{sec:supp:ablations}
Due to limited compute, we train the ablation models on a single dataset, Kubric, and
evaluate them on BEHAVIOR-1K and Dynamic Replica under ground-truth and VGGT-$\Omega$
geometry;
\emph{used} marks the setting of the main paper. 

\noindent\textbf{Distribution or a {3D} positional encoding.}
In our model, the log-density of the distribution is added as a bias to the logits of the
attention from the query bag to the target bag. 
Here we remove
this bias and instead apply Point RoPE~\cite{yuelitept2026} in the same attention: it rotates
the queries and keys by the {3D} offsets of the query-bag members from the query point and
of the target-bag members from the estimate, and has no parameters (\cref{tab:abl_rope}).
With ground-truth geometry on BEHAVIOR-1K, Point RoPE improves the occluded points over the
model with neither, with $13.6$ against $11.0$ AJ$_\text{occ}$-P, but stays below the
distribution at $14.9$, and it is the lowest of the three on visible points, with $33.5$
AJ-P against $33.9$ and $34.9$. On Dynamic Replica it is within $1.2$ of the distribution
on every metric, and under VGGT-$\Omega$ geometry the three are within $1.7$ of each other.
With ground-truth geometry on BEHAVIOR-1K, where occlusions are long, the distribution is
thus clearly ahead; in the other settings the two are close, within $1.3$ of each other on
every metric.

\TabAblRope

\noindent\textbf{Density or log-density.}
Our attention adds the log-density $\log \mathcal{D}^{(m)}_t(\mathbf{n}_j)$ to the attention.
Here we instead add the density $\mathcal{D}^{(m)}_t(\mathbf{n}_j)$ (\cref{tab:abl_density}). 
The density is worse on
occluded points: on
BEHAVIOR-1K it is behind on every occluded metric under both geometries, by $2.6$
AJ$_\text{occ}$-P and $3.2$ APD$_\text{occ}$-P with ground-truth geometry, and ahead by at
most $0.9$ on the visible ones. On Dynamic Replica, where occlusions are shorter, the two
are within $0.7$ of each other on every metric.

We attribute this to how each term changes the attention weights. With $s_j$ the logit
without the bias and $\mathcal{D}_j = \mathcal{D}^{(m)}_t(\mathbf{n}_j)$, the softmax gives
\begin{align}
  w_j^{\log} &= \frac{\exp(s_j + \log \mathcal{D}_j)}{\sum_l \exp(s_l + \log \mathcal{D}_l)}
             = \frac{\mathcal{D}_j \exp(s_j)}{\sum_l \mathcal{D}_l \exp(s_l)},
  \label{eq:supp:wlog} \\
  w_j^{\mathcal{D}} &= \frac{\exp(\mathcal{D}_j) \exp(s_j)}{\sum_l \exp(\mathcal{D}_l) \exp(s_l)}.
  \label{eq:supp:wdens}
\end{align}
With the log-density, each weight is multiplied by the density, so only the ratios
$\mathcal{D}_j / \mathcal{D}_l$ matter: scaling all densities by the same factor leaves the
weights unchanged. With the density, each weight is multiplied by $\exp(\mathcal{D}_j)$, so
the differences $\mathcal{D}_j - \mathcal{D}_l$ matter, and they grow with the size of the
density. For instance, take two neighbors with the same logit, $s_1 = s_2$, and densities
$\mathcal{D}_1 = 0.8$ and $\mathcal{D}_2 = 0.2$. With the log-density, the first neighbor
gets the weight $0.8/(0.8+0.2) = 0.8$; with the density, it gets
$e^{0.8}/(e^{0.8}+e^{0.2}) = 0.65$. If both densities are $10$ times larger, $8$ and $2$,
the log-density still gives $0.8$, while the density gives $e^{8}/(e^{8}+e^{2}) = 0.998$. Since the size of the density changes with the predicted covariance, the attention
then depends on how narrow the distribution is and not only on its shape.

\TabAblDensity

\noindent\textbf{Geometry foundation backbone.}
The tracking features come from a frozen geometry foundation model,
VGGT-$\Omega$ in our model. Here we take them instead from
DA3-Giant~\cite{lin2025da3}, with the same trainable DPT head on its tokens, and keep the
geometry and the rest of the tracker unchanged (\cref{tab:abl_backbone}). VGGT-$\Omega$ is
ahead on every AJ metric and on OA, on both benchmarks and under both geometries, for
instance by $2.8$ AJ$_\text{occ}$-P and $2.8$ OA on BEHAVIOR-1K with ground-truth geometry.
VGGT-$\Omega$ thus gives the better tracking features.

\TabAblBackbone

\noindent\textbf{Neighborhood size.}
All our models use bags of $J=32$ neighbors. 
Here we evaluate the
same model with $J=16$ and $J=48$ (\cref{tab:abl_k}).
With $J=16$ and ground-truth geometry, accuracy drops on almost every metric of both benchmarks, for instance by
$0.7$ AJ$_\text{occ}$-P on BEHAVIOR-1K and by $3.1$ AJ-P and $1.5$ AJ$_\text{occ}$-P on
Dynamic Replica. With $J=48$, the occluded metrics of BEHAVIOR-1K improve slightly, with
$15.2$ against $14.9$ AJ$_\text{occ}$-P, while Dynamic Replica is lower on every metric but
APD$_\text{occ}$-P. Under VGGT-$\Omega$ geometry, the three are within $1.1$ of each other on
every metric. $J=32$ is thus a good trade-off.

\TabAblK

\noindent\textbf{Multi-level neighborhood attention.}
TAPIP3D repeats its neighborhood attention over a pyramid of four progressively
downsampled feature clouds, while we run it once.
Here we train the
same model with the four-level pyramid (\cref{tab:abl_levels}). On BEHAVIOR-1K, four levels
are ahead or equal on every metric under both geometries, for instance by $2.8$ AJ-P and $1.1$
AJ$_\text{occ}$-P with ground-truth geometry, and equal on OA ($80.3$). On Dynamic Replica,
they are ahead on every occluded metric and behind on OA under both geometries; on visible
points they are behind on every metric with ground-truth geometry, and on AJ-P and AJ-N with
VGGT-$\Omega$ geometry. Although the VGGT-$\Omega$ features already encode global context,
four levels thus still help slightly, but they take \textbf{2× the training time} and \textbf{1.5× the inference time}. Since a single level already outperforms the baselines, we keep a single level.

\TabAblLevels

\section{Speed}
\label{sec:supp:speed}

We evaluate the speed on $72$-frame video sequences with $1{,}024$ query points, on one
NVIDIA L40S GPU (\cref{tab:supp:speed}). All methods use the same precomputed
VGGT-$\Omega$ geometry, BF16 precision, and their evaluation settings. \method{} runs at
$8.8$ FPS, close to TAPIP3D at $9.0$ FPS; 
TrackEverything runs at $6.8$ FPS and Point4D at $3.5$ FPS.

\TabSpeed

\section{Generalization to real videos}
\label{sec:supp:real}

\begin{figure*}[p]
  \centering
  \includegraphics[width=0.97\textwidth]{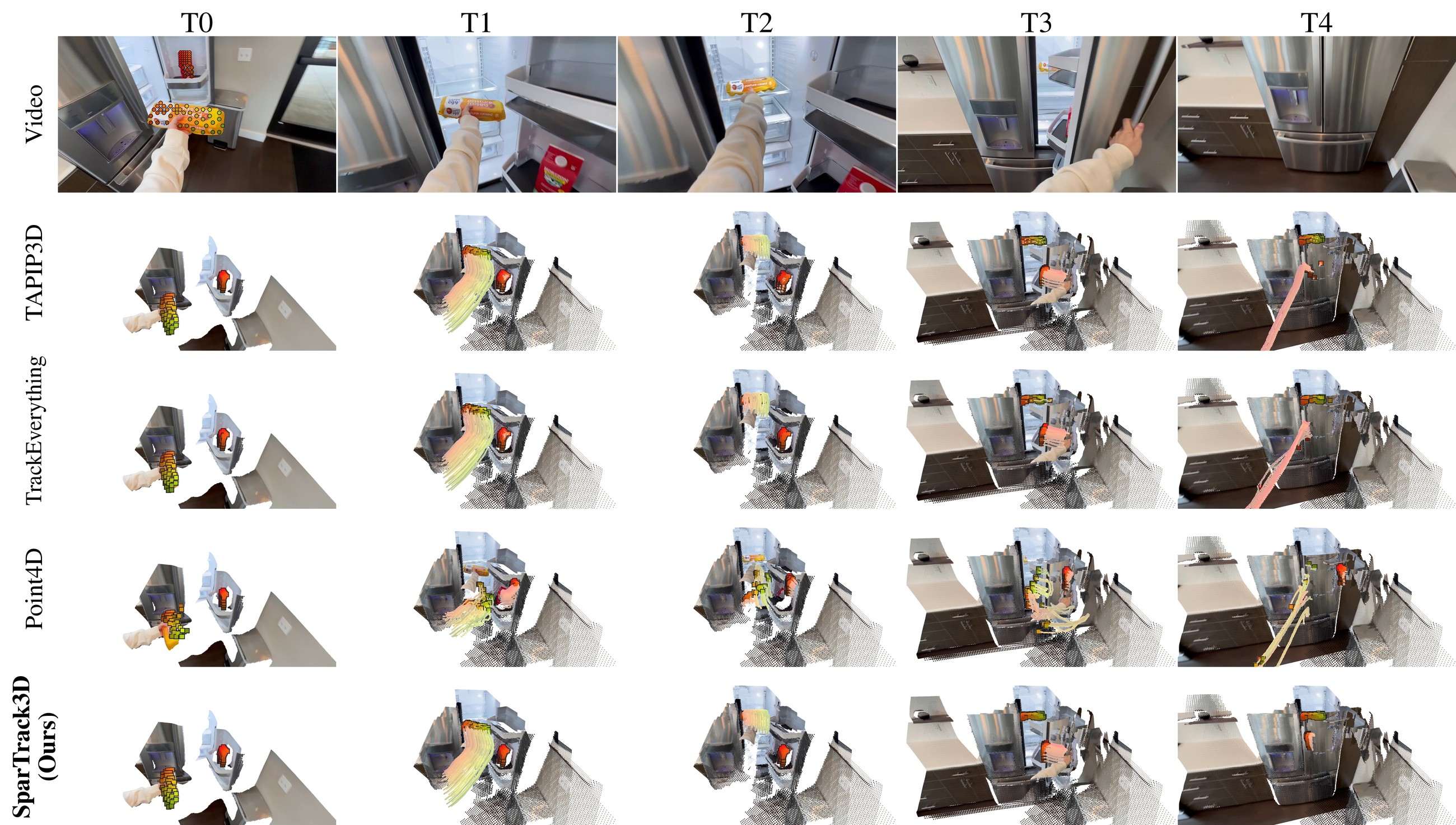}
  \caption{\textbf{Real video: fridge.} The colored points at T0 of the video row are the query
  points. An egg carton is put on a shelf; the door, holding a
  milk carton, closes in T3--T4. After the door closes, the milk tracks of TAPIP3D,
  TrackEverything and Point4D fall to the floor, and the Point4D egg tracks leave the shelf.
  Ours stay on the door and on the shelf.}
  \label{fig:supp:real_fridge}
  \vspace{-0.5mm}
  \includegraphics[width=0.97\textwidth]{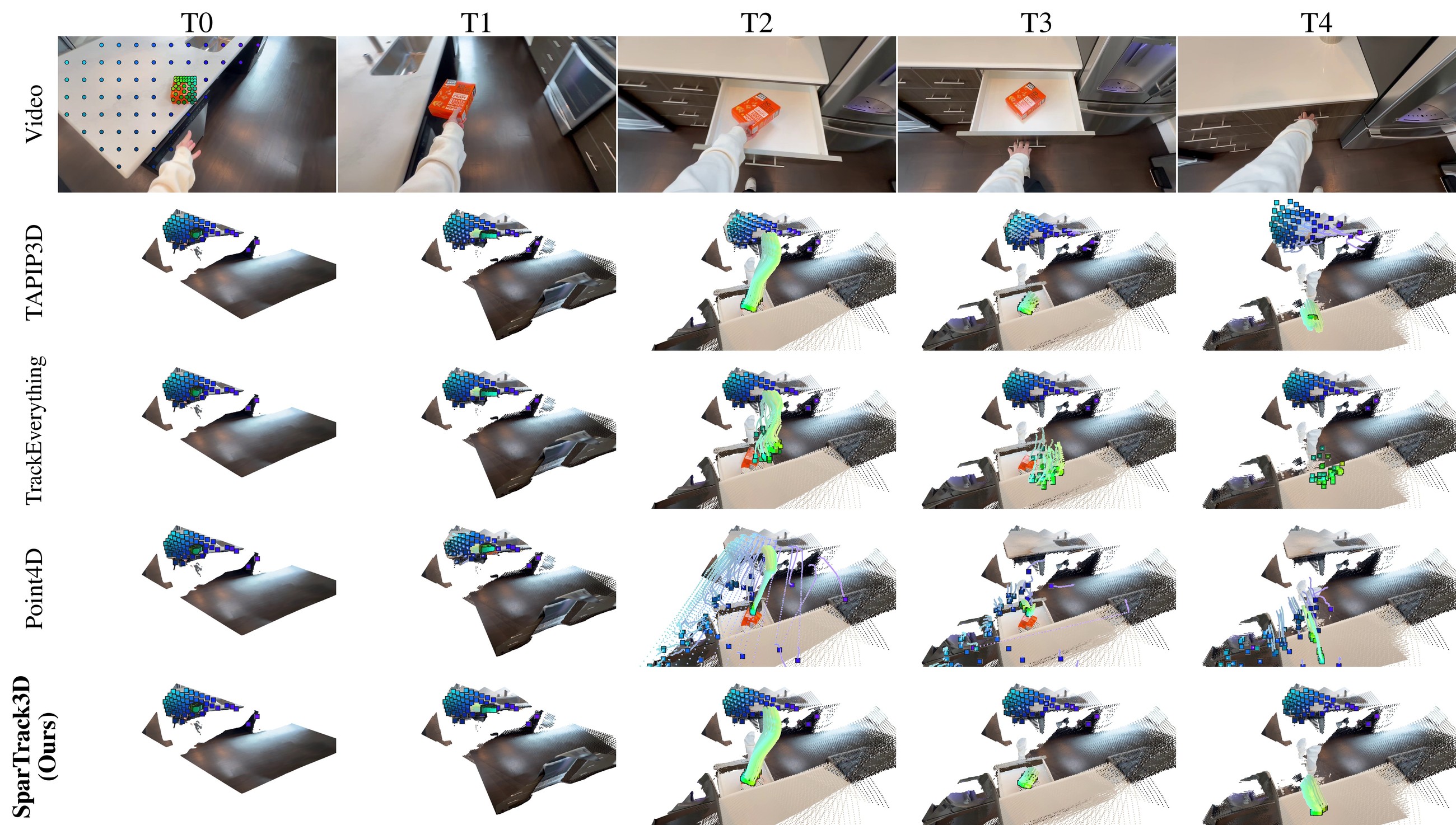}
  \caption{\textbf{Real video: drawer.} The colored points at T0 of the video row are the query
  points. A box (green) is put into a drawer, which closes in
  T3--T4; blue: static points on the counter. The TAPIP3D box tracks collapse and stop
  halfway, the TrackEverything ones scatter outside the drawer, and the TAPIP3D and Point4D
  counter points drift away. Ours follow the box into the cabinet and stay on the counter.}
  \label{fig:supp:real_drawer}
\end{figure*}

We build our occlusion benchmark only in simulation (BEHAVIOR-1K). The reason is that
annotating occluded points in real videos is very hard, e.g.\ for an object that moves with
a closing drawer. We therefore show more phone videos in which a
container closes over an object (\cref{fig:supp:real_fridge,fig:supp:real_drawer}). \method{} qualitatively outperforms the other methods: it
keeps the hidden objects in both videos and the static points on the counter, while every
baseline loses the hidden milk carton in the fridge video.

\section{More qualitative results}
\label{sec:supp:qual}

\begin{figure*}[p]
  \centering
  \includegraphics[width=0.97\textwidth]{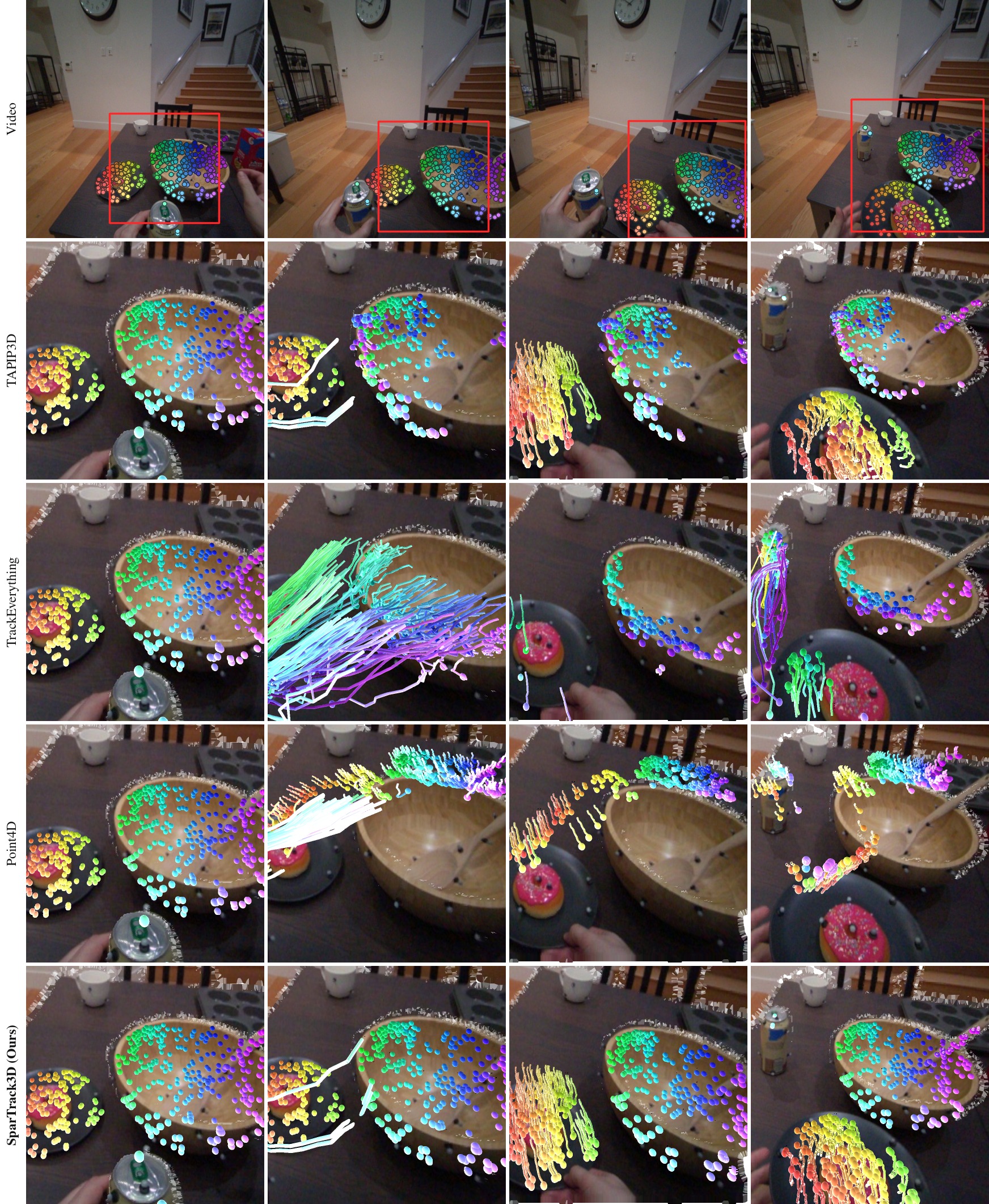}
  \caption{\textbf{Qualitative results on TAPVid-3D ADT.} Top: input video with the
  ground-truth points of each frame; the red box marks the region shown below. Below: {3D}
  tracks of each method on the point cloud of that frame, seen from that frame's camera
  moved slightly back. Many TrackEverything and Point4D
  tracks leave the bowl and the plate; ours stay on them.}
  \label{fig:supp:qual_adt}
\end{figure*}

\begin{figure*}[p]
  \centering
  \includegraphics[width=0.99\textwidth]{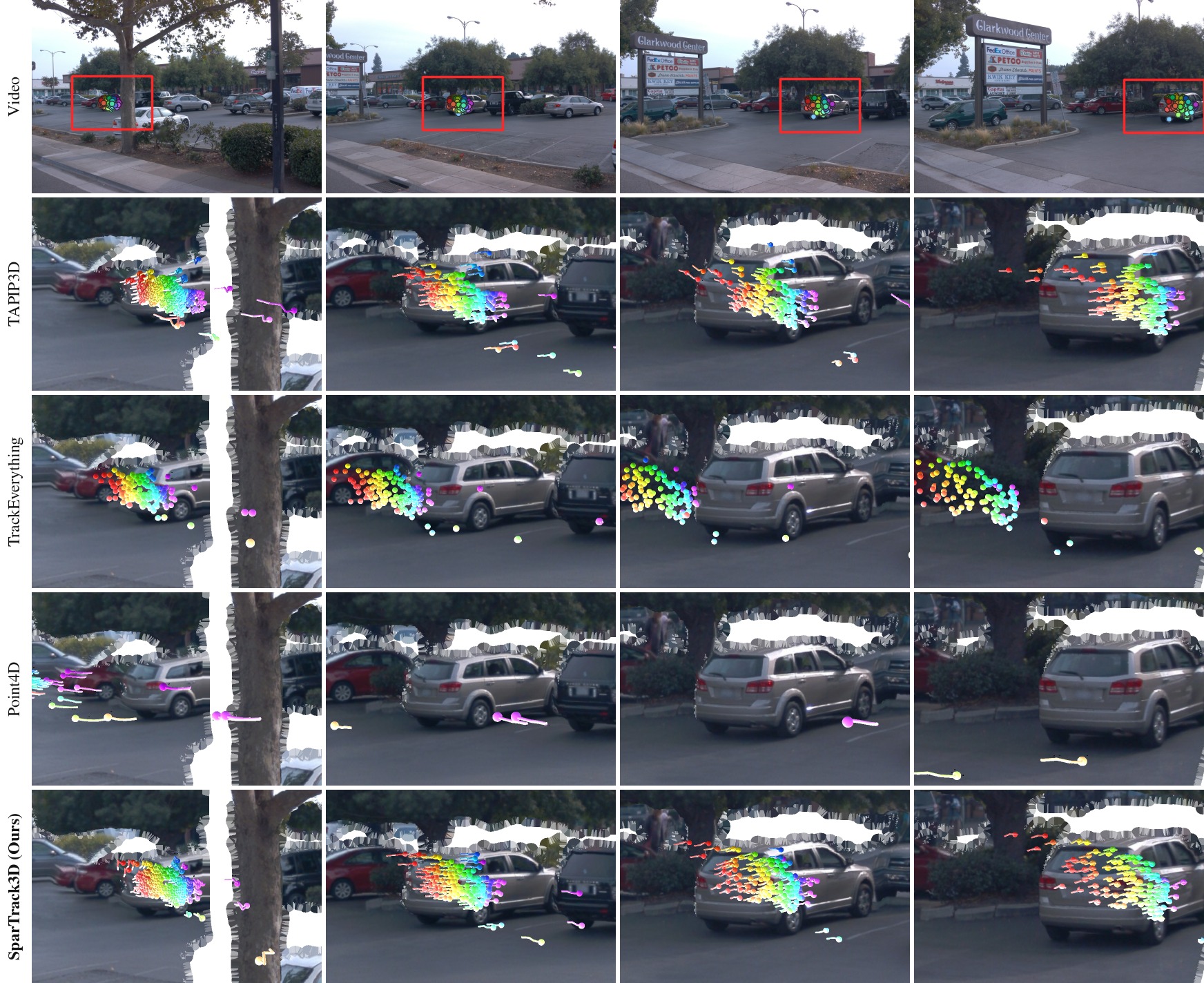}
  \caption{\textbf{Qualitative results on TAPVid-3D DriveTrack.} The points are
  queried in a later frame, because a tree hides
  most of the car in the first column. The TrackEverything points fall behind the moving
  car and few Point4D points remain on it; TAPIP3D and ours follow the car.}
  \label{fig:supp:qual_dt}
\end{figure*}

\begin{figure*}[p]
  \centering
  \includegraphics[width=0.99\textwidth]{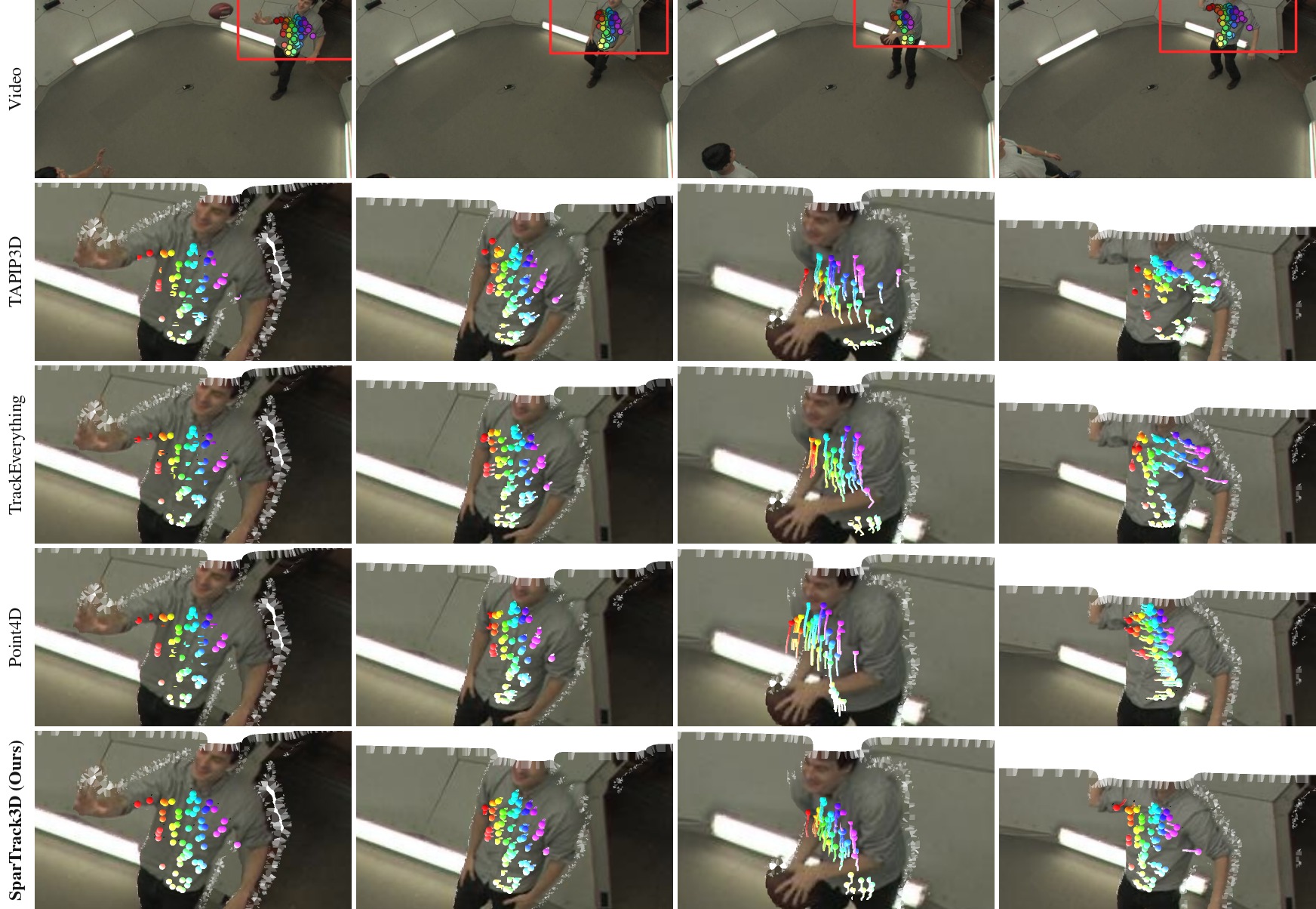}
  \caption{\textbf{Qualitative results on TAPVid-3D PStudio.} A person catches a football.
  In the last column, the TrackEverything tracks stretch beyond the shirt and the Point4D
  points bunch up on one side; ours keep their layout on the shirt.}
  \label{fig:supp:qual_ps}
\end{figure*}

\Cref{fig:supp:qual_adt,fig:supp:qual_dt,fig:supp:qual_ps} show qualitative results on
TAPVid-3D, one video from each subset (ADT, DriveTrack and PStudio). \method{} stays on the
tracked objects in all three videos, while the tracks of the other methods drift in several
of them.

\clearpage   %

\end{document}